\pdfoutput=1
\makeatletter
\disable@package@load{XCharter}{}
\disable@package@load{newtxmath}{}
\makeatother
\documentclass[10pt,onecolumn]{cleantechnicalreport}

\DeclareMathSizes{13}{12}{9}{6}
\usepackage[authoryear,sort&compress,round]{natbib}
\usepackage{hybridfrontmatter}
\usepackage{array}
\usepackage{wrapfig}
\hypersetup{linkcolor=blue,citecolor=blue,urlcolor=blue}
\patchcmd{\abscontent}
  {{\centering\headingfont\color{ReportTheme}Abstract\par} \vspace{3mm}}
  {}{}{\PackageError{paper}{Abstract heading not found}{Check hybridfrontmatter.sty}}
\makeatletter
\patchcmd{\maketitle}
  {{\centering\color{ReportTheme}\rule{\linewidth}{1.2pt}\par}%
   \vspace{6mm}%
   {\centering\ReportTitleFont\@title\par}%
   \vspace{5mm}%
   {\centering\color{ReportTheme}\rule{\linewidth}{1.2pt}\par}}
  {{\centering\ReportTitleFont\@title\par}}
  {}{\PackageError{paper}{Title block not found}{Check hybridfrontmatter.sty}}
\patchcmd{\maketitle}{\vspace{6mm}}{\par\kern 7pt}{}{\PackageError{paper}{Author spacing missing}{}}
\patchcmd{\maketitle}{\vspace{5mm}}{\par\kern 12pt}{}{\PackageError{paper}{Abstract spacing missing}{}}
\makeatother
\patchcmd{\abscontent}{boxrule=1.2pt}{boxrule=0pt,frame hidden}
  {}{\PackageError{paper}{Abstract frame not found}{Check hybridfrontmatter.sty}}
\newcommand{\FrontRoman}{\normalfont\fontencoding{OT1}\fontfamily{cmr}}
\renewcommand{\ReportTitleFont}{\FrontRoman\bfseries\fontsize{17.28}{21}\selectfont}
\renewcommand{\ReportAuthorFont}{\FrontRoman\bfseries\fontsize{12}{14}\selectfont}
\definecolor{ReportAbstractBackground}{HTML}{EAF3FA}
\newcommand{\FrontPatch}[2]{\patchcmd{\abscontent}{#1}{#2}{}{\PackageError{paper}{Abstract layout mismatch}{Check hybridfrontmatter.sty}}}
\FrontPatch{\normalfont\fontsize{10}{13}}{\FrontRoman\fontsize{10}{11.8}}
\FrontPatch{arc=10pt}{arc=5pt}
\FrontPatch{outer arc=10pt}{outer arc=5pt}
\FrontPatch{left=18pt}{left=14pt}
\FrontPatch{right=18pt}{right=14pt}
\FrontPatch{top=15pt}{top=10pt}
\FrontPatch{bottom=15pt}{bottom=10pt}
\newcolumntype{N}{w{c}{\numwidth}}
\newcommand{\lwm}{\texorpdfstring{L\textsuperscript{2}WM}{L2WM}}
\newcommand{\R}{\mathbb{R}}
\newcommand{\E}{\mathbb{E}}
\newcommand{\tr}{\operatorname{tr}}
\newcommand{\range}{\operatorname{range}}
\newcommand{\norm}[1]{\lVert#1\rVert}
\newcommand{\sq}[1]{\lVert#1\rVert^2}
\newcommand{\fr}[1]{\lVert#1\rVert_F^2}
\newcommand{\tail}{\mathcal{T}}
\newtheorem{proposition}{Proposition}
\newcommand{\fig}[2]{%
  \begin{figure}[!htb]
  \centering
  \includegraphics[width=\linewidth]{figures/#1.pdf}
  \caption{#2}\label{fig:#1}
  \end{figure}}

\newsavebox{\tablemeasure}
\newcommand{\dataTable}[3]{%
  \begingroup
  \renewcommand{\arraystretch}{1.06}%
  \def\numwidth{53pt}%
  \ifnum#1=14 \def\numwidth{54pt}\fi
  \ifnum#1=26 \def\numwidth{31pt}\fi
  \setlength{\tabcolsep}{0pt}%
  \sbox{\tablemeasure}{\begin{tabular}{#2}#3\end{tabular}}%
  \setlength{\tabcolsep}{\dimexpr(\linewidth-\wd\tablemeasure-0.1pt)/#1\relax}%
  \begin{tabular}{#2}#3\end{tabular}%
  \endgroup}
\hypersetup{pdftitle={The Geometry of Action-Induced Change in World Models},pdfauthor={Anonymous Authors}}

\title{The Geometry of Action-Induced Change in World Models}
\author{Yupu Yao}[yjy5437@psu.edu]
\author{Lu Cheng}[lqc5822@psu.edu]

\affil{Pennsylvania State University}
\reportcode{https://github.com/yupuyao/l2wm}
\reportwebsite{https://yupuyao.github.io/l2wm.github.io}

\begin{abstract}
World models (WMs) for visual planning must retain rich state information to distinguish physical configurations while predicting the effects of thousands of candidate actions efficiently. We show that these two requirements need not share the same dimensionality. Counterfactual simulator probes across four visual control benchmarks reveal that immediate action-induced latent responses are locally low-dimensional even when states are high-dimensional, and that the dominant response subspaces rotate across physical configurations. Motivated by this geometry, we introduce the Locally Linear WM (\lwm{}), which preserves the full latent state through a residual connection while factoring each transition into a history-conditioned low-rank update subspace and an action-dependent coordinate mixer. This separation lets candidate actions be encoded in parallel without discarding recurrent state updates. Across four benchmarks, \lwm{} reaches 93.3\% average planning success across three seeds, improving on LeWM by 10.0 percentage points while cutting mean planning latency by a factor of $9.66$. Holding the learned update subspace fixed along a rollout lowers planning success by 5.9 percentage points and degrades multi-step action ranking. The local geometry of action-induced change thus offers a practical principle for designing fast, accurate WMs.
\end{abstract}

\begin{document}
\maketitle
\setlength{\parindent}{0pt}
\clubpenalty=10000
\widowpenalty=10000

\noindent\begin{minipage}{\linewidth}
\captionsetup{type=figure}
\centering
\includegraphics[width=\linewidth]{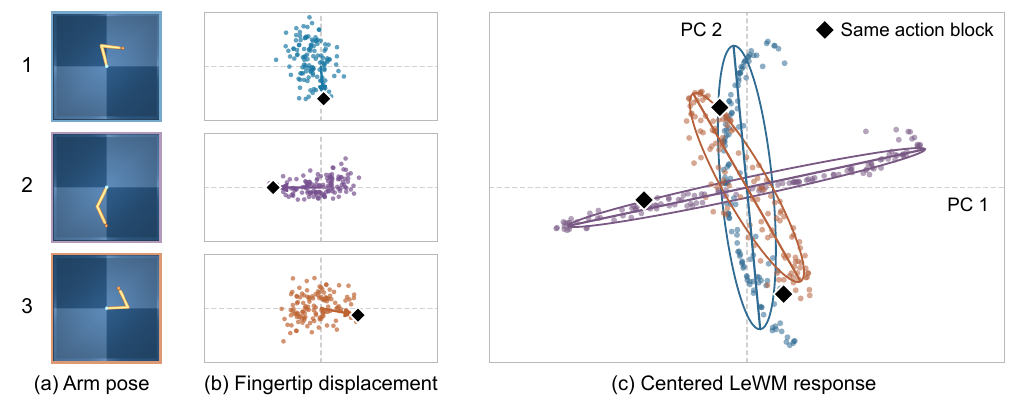}
\caption{\textbf{High-dimensional states can have low-dimensional, state-dependent responses to action.}
Each pose receives the same 128 held-out action blocks. Colors identify poses and diamonds track the same block across poses. Lines mark the major axes of $1.5\sigma$ ellipses in a shared PCA plane that captures 34.9\% of fitting variance. In the full latent space, capturing 95\% of variance requires 73 directions for states but only 4.5 on average for responses to action at a fixed state.}
\label{fig:hero}
\end{minipage}\par

\section{Introduction}
A world model (WM) must represent both an environment's current configuration and how that configuration changes under action, yet capturing the state can require far more dimensions than describing immediate control responses. Consider a robot reaching for a cup with its elbow bent up or down. Although its hand can occupy the same position in both poses, the effect of a joint rotation depends on the full arm configuration \citep{lynchpark}. Discarding pose yields wrong motion predictions, yet once the pose is known, immediate responses to joint rotations span far fewer directions than all possible arm configurations.

This asymmetry directly affects visual planning, where a WM rolls out thousands of imagined trajectories before selecting an action \citep{planet}. Joint-embedding predictive architectures (JEPAs) avoid pixel reconstruction by predicting in latent space \citep{path,vjepa,dinoWM}, leaving the dynamics predictor as the main latency bottleneck. Existing latent predictors navigate this bottleneck along three directions. Recurrent models such as PLDM, DINO-WM, and LeWM update the full state at every step with dense sequential networks \citep{pldm,dinoWM,lewm}, incurring high rollout cost. Direct endpoint predictors such as Fast-LeWM skip intermediate state updates by mapping action prefixes straight to future states \citep{fastlewm}, giving up step-by-step state feedback when action effects shift along a trajectory. Structured alternatives impose affine or operator transitions \citep{leon,salt}, separate static context from dynamics \citep{lrc,ddp}, or compress states into a fixed global basis \citep{rom}, yet do not explicitly characterize how a high-dimensional state can remain intact while immediate action-induced updates occupy a low-dimensional, state-dependent subspace.

We ask whether visual WMs can retain a high-dimensional state while restricting local action-induced updates to a low-dimensional, state-dependent subspace. Because a single logged transition exposes only one action's outcome rather than variation across alternatives \citep{adwm}, we reset identical simulator states and probe many action sequences from each. Across four visual control benchmarks, local action responses have much lower effective rank than either all states or responses pooled across states. As Figure~\ref{fig:hero} illustrates, identical controls displace the latent state along different directions from different configurations, so a shared low-rank basis suited to one configuration discards distinctions between candidate futures at another.

Guided by this geometry, we introduce the Locally Linear World Model (\lwm{}) and its Multi-Head Low-Rank Operator (MuLO). MuLO preserves the full latent state through a residual connection, predicts a low-rank update subspace from recent history, and delegates action mixing to a separate nonlinear action encoder. Because sampling-based planners know all candidate action sequences before simulation \citep{icem} but not the intermediate states they will visit, MuLO precomputes the action-dependent factors in parallel and restricts sequential rollout computation to the state-conditioned updates. Our work makes three contributions.

\begin{itemize}[leftmargin=*]
\item We characterize local action-response subspaces across four tasks, prove bounds showing directional misalignment explains over 94\% of shared-basis cost, and show that path missed energy predicts when subspace adaptation improves action selection.
\item We propose MuLO to decouple state-dependent update directions from parallel action mixing and prove that rank-one adaptive updates can yield full-rank endpoint covariance in two steps.
\item We show that \lwm{} reaches 93.3\% mean planning success at 59.3\,ms per solve and 80.8\% in ten-step open-loop planning across three seeds, and isolate via fixed-weight interventions how subspace adaptation improves planning and action ranking while coordinate error dominates remaining centered error.
\end{itemize}

\section{Local Low-Rank Geometry of Latent Dynamics}\label{sec:geometry}

\subsection{Measuring Action-Induced Subspaces}
Planning requires distinguishing alternative action outcomes rather than merely tracking motion common to all actions \citep{adwm}. In TwoRoom, PushT, Reacher, and Cube \citep{swm,lewm}, we restore each simulator to 96 reset states per task and apply 256 diverse five-control action blocks per state, using 128/128 splits for held-out basis evaluation as detailed in Appendix~\ref{app:geometry}. Let $E$ be a frozen LeWM encoder of dimension $d$, $\boldsymbol z_i$ the initial observation embedding, and $F(s_i,\boldsymbol a)$ the successor observation after action block $\boldsymbol a$. The latent response and its covariance are
\begin{equation}\label{eq:responses}
 \boldsymbol x_i(\boldsymbol a)=E(F(s_i,\boldsymbol a))-\boldsymbol z_i,
 \qquad C_i=\operatorname{Cov}_{\boldsymbol a}[\boldsymbol x_i(\boldsymbol a)] .
\end{equation}
Centering over actions removes mean displacement and isolates action-dependent variation. For a rank budget $r<d$, independent actions $\boldsymbol a$ and $\boldsymbol a'$ from state $i$ with $\boldsymbol\Delta_i=\boldsymbol x_i(\boldsymbol a)-\boldsymbol x_i(\boldsymbol a')$, and a rank-$r$ orthogonal projector $P_i$, the fraction of squared pairwise response distance discarded is
\begin{equation}\label{eq:missed}
 \varepsilon(P)
 =\frac{\E_{i,\boldsymbol a,\boldsymbol a'}\sq{(I-P_i)\boldsymbol\Delta_i}}
        {\E_{i,\boldsymbol a,\boldsymbol a'}\sq{\boldsymbol\Delta_i}} .
\end{equation}
Because $\E[\boldsymbol\Delta_i\boldsymbol\Delta_i^\top\mid i]=2C_i$, this missed energy equals the discarded fraction of response variance. When $P_i\boldsymbol\Delta_i=0$, the projected outcomes of $\boldsymbol a$ and $\boldsymbol a'$ become indistinguishable, so missed energy quantifies lost action discrimination, although retaining variance alone does not guarantee accurate action ranking.

\subsection{The Cost of a Shared Subspace}
A local basis adapts to each covariance $C_i$, whereas a shared basis must fit the pooled covariance $\bar C=\E_i C_i$. By Fan's theorem \citep{fan} and the principal component analysis (PCA) variance criterion \citep{pcareview}, the optimal rank-$r$ projector for $C$ captures the sum $K_r(C)$ of its $r$ largest eigenvalues, leaving tail variance $\tail_r(C)=\tr C-K_r(C)$. The excess variance lost by sharing one basis is
\begin{equation}\label{eq:gain}
 G_r=\tail_r(\bar C)-\E_i\tail_r(C_i)\geq 0 ,
\end{equation}
which vanishes precisely when a common rank-$r$ projector is optimal almost everywhere.

\begin{proposition}\label{prop:gap}
Let $\tau_i=\lambda_{r+1}(C_i)$ be the first discarded eigenvalue, ordered nonincreasingly, and let $S_i=(C_i-\tau_i I)_+$ be the positive spectral part above this cutoff. Then
\begin{equation}\label{eq:bound}
  \tail_r(\E_i S_i)\leq G_r\leq \tail_r(\E_i S_i)+r\,\E_i\tau_i .
\end{equation}
\end{proposition}
The lower bound isolates directional misalignment among locally dominant directions, as proved in Appendix~\ref{app:proof-gap}. Under any shared orthogonal projector $P$, a leading unit eigenvector $\boldsymbol u$ of $C_i$ with eigenvalue $\lambda>\tau_i$ contributes $(\lambda-\tau_i)\sin^2\theta$ to the directional loss $\E_i\tr((I-P)S_i)$, where $\theta$ is its angle to that subspace in Figure~\ref{fig:geometry}(a). Minimizing over rank-$r$ projectors yields $\tail_r(\E_i S_i)$. Pure rescaling $C_i=\alpha_i C$ with $\alpha_i\geq0$ incurs zero sharing cost, and whenever every $C_i$ has rank at most $r$, the lower bound is exact.

\subsection{Empirical Geometry and Design Implications}
  \begin{wraptable}{r}{0.56\linewidth}
  \centering
  \vspace{-6pt}
  {\small\setlength{\tabcolsep}{2pt}%
\begin{tabular*}{\linewidth}{@{\extracolsep{\fill}}lrrrr@{}}
\toprule
Measure & TwoRoom & PushT & Reacher & Cube \\
\midrule
State rank & 87 & 87 & 73 & 99 \\
Pooled response rank & 83 & 71 & 66 & 93 \\
Mean local response rank & 18.4 & 5.2 & 4.5 & 13.6 \\
\addlinespace[3pt]
Cost of sharing (\%) & 47.1 & 29.9 & 30.8 & 49.0 \\
Lower bound (\%) & 44.3 & 29.9 & 30.8 & 47.5 \\
Bound / cost (\%) & 94.2 & 99.8 & $>99.9$ & 96.8 \\
\bottomrule
\end{tabular*}%
}

\par
  \caption{\textbf{Pooling responses across states raises effective rank.}
$r_{95}$ counts the directions capturing 95\% of variance, with local values averaged over states. Sharing cost and its directional lower bound are normalized by total response variance.}\label{tab:geometry}
  \vspace{-4pt}
  \end{wraptable}
Action responses are locally low-rank, yet their subspaces rotate strongly across configurations. In the $d=192$ LeWM latent space summarized in Table~\ref{tab:geometry}, capturing 95\% of local action-response variance requires far fewer directions than capturing either global state variance or responses pooled across states. At rank $r=32$, Figure~\ref{fig:geometry}(b) shows that directional misalignment explains over 94\% of the sharing cost, while even an oracle shared basis with held-out access needs 89 to 139 directions to match $r$ local directions on unseen actions in Appendix~\ref{app:geometry}. Across Tables~\ref{tab:actions} and~\ref{tab:encoders} in Appendix~\ref{app:geometry}, this local advantage persists under uniform random controls and across RGB patches, DINOv2 \citep{dinov2}, and Fast-LeWM \citep{fastlewm}, whereas it vanishes for an untrained vision transformer (ViT). Local low-rank structure is thus a property of learned visual representations rather than LeWM alone.

Visual state cues the local subspace, whereas action mixing inside it is nonlinear. In Figure~\ref{fig:geometry}(c), transferring a basis from a visually nearest rather than a random state reduces missed energy on every task, dropping from 59.6\% to 7.7\% on Reacher, whereas even per-state affine maps from action vectors leave 29.1--77.0\% of training response energy unexplained. These findings motivate inferring a low-rank update subspace from recent latent history while learning nonlinear action mixing within it.

\fig{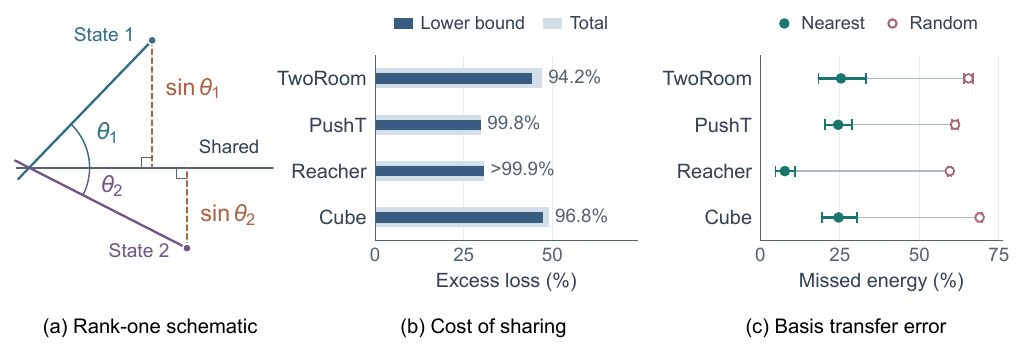}{\textbf{A shared basis discards locally important directions.}
(a) Squared perpendicular residual of a unit direction, $\sin^2\theta_i$. (b) Fraction of the sharing cost accounted for by the lower bound at rank $r$. (c) Basis transfer from nearest or random states, where whiskers indicate 95\% intervals over states and actions.}

\subsection{Trajectory-Dependent Subspace Geometry}
\label{sec:trajectory_geometry}

A large global sharing cost in Proposition~\ref{prop:gap} does not automatically require adapting update directions during a rollout, because short trajectories can stay inside one region where the initial basis remains accurate. To isolate this distinction, we construct a controlled system with two rank-two response planes sharing the $x$-axis at angle $\alpha$ in Figure~\ref{fig:rotation}(a), governed by $\boldsymbol z_{t+1}=\boldsymbol z_t+U_{\alpha}(\boldsymbol z_t)\boldsymbol a_t$ with orthonormal columns $U_{\alpha}(\boldsymbol z_t)^\top U_{\alpha}(\boldsymbol z_t)=I_2$. Varying $\alpha$ rotates the planes at fixed local rank and step length, yielding normalized global sharing cost $\frac{1}{2}\sin^2(\alpha/2)$ for equally weighted regions and isotropic actions, as derived in Appendix~\ref{app:rotation}.

Identical global sharing costs can produce opposite action-selection outcomes. At $\alpha=55^\circ$, a shared plane discards 10.7\% of response energy. When starts allow five-step trajectories to cross between regions, holding the initial plane fixed selects the best sequence in only 41.6\% of cases, whereas moving starts beyond the five-step reachable distance restores top-1 agreement to 100\% at the same global sharing cost. Continuous search with the cross-entropy method (CEM) \citep{cem,planet} shows the same gap in Figure~\ref{fig:rotation}(b), where adapting the plane preserves high success as $\alpha$ grows.

To measure motion outside the initial response subspace with projector $P_0$ along increments $\Delta\boldsymbol z_t=\boldsymbol z_{t+1}-\boldsymbol z_t$, we extend missed energy to a rollout as
\begin{equation}\label{eq:epath}
    \varepsilon_{\mathrm{path}}
    =
    \frac{\E\sum_t\sq{(I-P_0)\Delta\boldsymbol z_t}}
         {\E\sum_t\sq{\Delta\boldsymbol z_t}}.
\end{equation}
Across held-out rotation angles and initial distances in Figure~\ref{fig:rotation}(c), predicting the top-1 agreement gain from $\varepsilon_{\mathrm{path}}$ on independent probe trajectories cuts mean absolute error from 20.1 to 5.6 percentage points (pp) relative to global sharing cost. Subspace adaptation therefore helps to the extent that candidate rollouts leave the initial subspace.

\fig{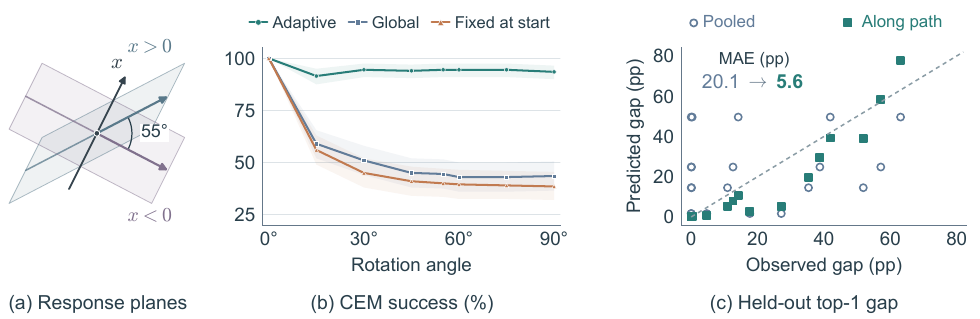}{\textbf{The benefit of adaptation depends on the geometry encountered along a trajectory.}
(a) Two rank-two response planes share the $x$-axis, and their perpendicular cross-section shows the angle between them. (b) Five-step CEM success as the angle increases, with 95\% intervals over 200 starts. (c) Predicted and observed gains in top-1 agreement from adapting the initial response plane across 20 held-out combinations of rotation angle and initial distance, where the diagonal indicates exact prediction.}

\section{\lwm{}: Locally Linear World Models}\label{sec:model}

\subsection{Multi-Head Low-Rank Operator}\label{sec:mulo}
Let $\boldsymbol z_t\in\R^d$ be the current latent state, $\boldsymbol h_t=(\boldsymbol z_t,\boldsymbol z_{t-1},\ldots,\boldsymbol z_{t-L+1})\in\R^{Ld}$ its recent history of length $L$, and $\boldsymbol a_t$ an action block. Motivated by Section~\ref{sec:geometry}, \lwm{} predicts the successor state with MuLO via
\begin{equation}\label{eq:update}
 \hat{\boldsymbol z}_{t+1}
 = \boldsymbol z_t + U_\psi(\boldsymbol h_t)\,D_\theta(\boldsymbol a_t)\,V_\phi(\boldsymbol h_t)\,\boldsymbol z_t .
\end{equation}
As Figure~\ref{fig:operator} shows, state-conditioned networks map $\boldsymbol h_t$ to read and write factors $V_\phi(\boldsymbol h_t)\in\R^{r\times d}$ and $U_\psi(\boldsymbol h_t)\in\R^{d\times r}$, while the action encoder outputs a mixer $D_\theta(\boldsymbol a_t)\in\R^{r\times r}$ combining the $r$ read features before writing the residual back into $\R^d$. Restricting the full residual update is stronger than constraining centered action responses alone because it also confines the mean displacement to the same rank-$r$ subspace. Empirically, Table~\ref{tab:mean_displacement} in Appendix~\ref{app:geometry} shows that although mean displacement accounts for a substantial share of total update energy, rank-$r$ subspaces fitted strictly to centered responses already capture over 98\% of held-out mean-displacement energy, and learned \lwm{} subspaces recover over 91\% across all four tasks.

\fig{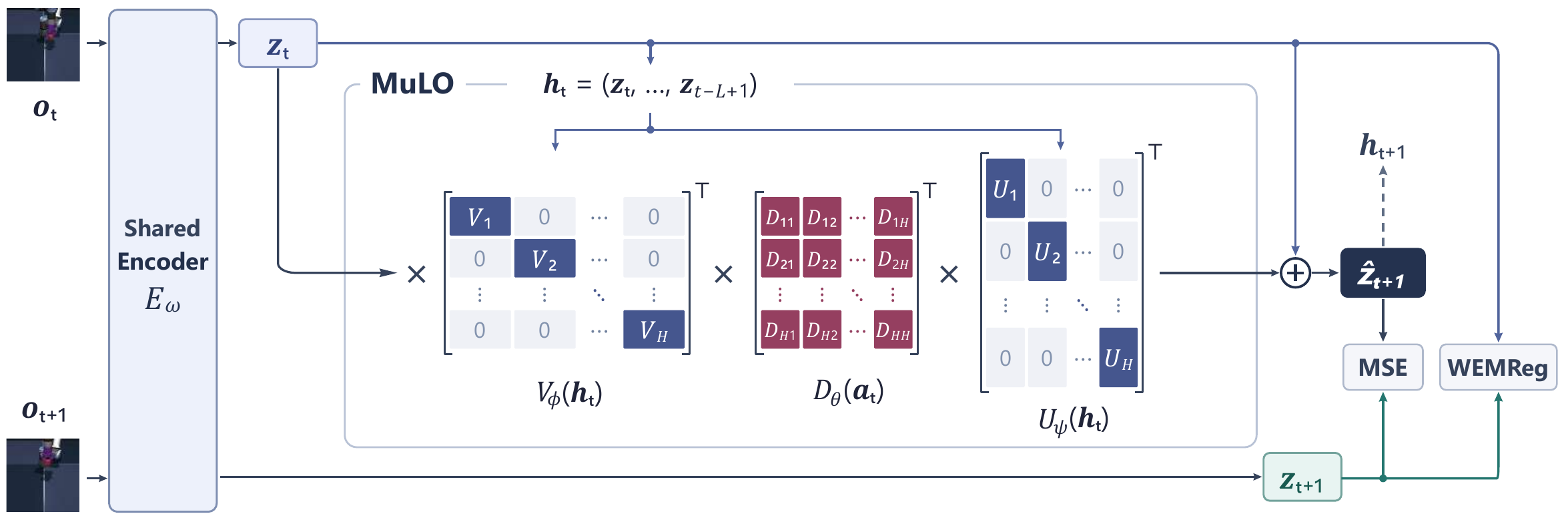}{\textbf{History selects update directions and actions mix their coordinates.}
The predicted state enters the next history, so the update subspace evolves over time. Each of the $H$ heads reads and writes $r/H$ features from $d/H$ channels, and a dense action-dependent mixer couples all heads. WEMReg \citep{atlas} discourages representation collapse.}

At a fixed history $\boldsymbol h_t$, all candidate actions share one low-rank update subspace,
\begin{equation}\label{eq:action}
 \hat{\boldsymbol z}_{t+1}(\boldsymbol a)-\hat{\boldsymbol z}_{t+1}(\boldsymbol a')
 \ \in\ \range\bigl(U_\psi(\boldsymbol h_t)\bigr).
\end{equation}
Fixing the factors yields a linear map with a low-rank residual \citep{watter,banijamali}.

This factorization maps directly onto sampling-based planning and efficient execution. Because $D_\theta(\boldsymbol a_t)$ depends only on action, MuLO precomputes all candidate mixing matrices in one batched pass per CEM iteration and reserves sequential rollouts for the history-conditioned factors, with Section~\ref{sec:coefficients} testing whether joint state-action coordinate prediction improves planning. To keep factor generation lightweight, MuLO partitions the $d$ channels and $r$ directions into $H$ equal groups, where $H$ divides both $d$ and $r$, so $U_\psi(\boldsymbol h_t)$ and $V_\phi(\boldsymbol h_t)$ are block diagonal while $D_\theta(\boldsymbol a_t)$ couples all heads densely, reducing residual multiply-accumulate operations from $d^2$ to $2dr/H+r^2$.

\subsection{Multi-Step Expressivity Beyond the Local Rank}
From a fixed initial state, a static rank-$r$ update subspace confines every trajectory to an affine subspace of dimension at most $r$, whereas state-dependent update directions reorient across steps and lift this ceiling.

\begin{proposition}\label{prop:reach}
From a single start, two applications of a smooth state-dependent residual operator of rank at most one can yield endpoint covariance $I_d/d$, even for scalar actions with the second action fixed.
\end{proposition}
Proposition~\ref{prop:reach} separates local update rank from the affine dimension of multi-step endpoints. Constructively, a scalar first action shifts the state along one coordinate axis, and a state-dependent rank-one update at step two maps that scalar position onto orthogonal sinusoids spanning $\R^d$, as proved in Appendix~\ref{app:proof-reach} and illustrated in Figure~\ref{fig:endpoints}.

\subsection{End-to-End Training}\label{sec:training}
A visual encoder $E_\omega$ maps each observation $\boldsymbol o_t$ to $\boldsymbol z_t=E_\omega(\boldsymbol o_t)$, and MuLO rolls out autoregressively for up to $K$ steps. Encoder and predictor are trained jointly against encoded targets with WEMReg \citep{atlas}, which prevents representation collapse by aligning random one-dimensional projections of batch embeddings $\boldsymbol Z$ with a standard Gaussian via sliced Wasserstein distances \citep{swae,ot},
\begin{equation}\label{eq:loss}
 \mathcal L_{\mathrm{L^2WM}}
 =
 \sq{\hat{\boldsymbol z}_{t+1}-\boldsymbol z_{t+1}}
 +\lambda\,\operatorname{WEMReg}(\boldsymbol Z).
\end{equation}

\section{Planning Performance and Computational Efficiency}\label{sec:planning}

We compare \lwm{} against latent WMs spanning recurrent predictors, direct endpoint predictors, and structured operators, namely PLDM \citep{pldm}, LeWM with SIGReg and with WEMReg \citep{lewm,atlas}, Fast-LeWM \citep{fastlewm}, and SALT \citep{salt}, averaging across three training seeds over 200 paired episodes per task on TwoRoom, PushT, Reacher, and Cube \citep{swm}. Our main \lwm{} pairs a ViT-Tiny visual encoder and projection head \citep{vit,deit} with MuLO configured at $d=192$, $r=32$, $H=4$ heads, history length $L=3$, training horizon $K=5$ steps, and WEMReg weight $\lambda=3$, cutting residual multiply-accumulate operations by $9\times$ over a dense $d\times d$ operator, with architectural details in Appendix~\ref{app:model}. Following prior work \citep{dinoWM,lewm}, CEM minimizes squared terminal latent distance to the goal under identical initializations and paired Gaussian proposals, evaluating 300 five-block sequences across 30 iterations before executing 25 controls and replanning once for 50 controls total. Solve latency times the search from cached embeddings, excluding image encoding and simulator stepping, as detailed in Appendix~\ref{app:planning}.

\subsection{Local Low-Rank Dynamics in Planning}\label{sec:contact}
  \begin{table}[!htb]
  \centering
  {\small\setlength{\tabcolsep}{2.5pt}%
\begin{tabular*}{\linewidth}{@{\extracolsep{\fill}}lcccccc@{}}
\toprule
Model & TwoRoom & PushT & Reacher & Cube & Mean
& Speedup \\
\midrule
PLDM
& $94.5 \pm 0.5$ / 540.5
& $81.0 \pm 1.3$ / 541.1
& $88.7 \pm 3.0$ / 541.7
& $56.8 \pm 1.5$ / 555.6
& $80.3 \pm 0.8$ / 544.7
& 9.19$\times$ \\
LeWM\textsubscript{SIGReg}
& $83.2 \pm 0.6$ / 570.5
& $93.8 \pm 1.2$ / 570.9
& $93.0 \pm 2.3$ / 574.0
& $63.3 \pm 0.3$ / 574.0
& $83.3 \pm 0.7$ / 572.4
& 9.66$\times$ \\
LeWM\textsubscript{WEMReg}
& $95.4 \pm 1.5$ / --
& $94.3 \pm 1.6$ / --
& $91.0 \pm 0.5$ / --
& $62.6 \pm 0.8$ / --
& $85.8 \pm 0.6$ / --
& -- \\
Fast-LeWM
& $87.3 \pm 0.3$ / 143.8
& $94.2 \pm 1.0$ / 143.3
& $92.8 \pm 3.4$ / 143.9
& $67.2 \pm 0.6$ / 144.9
& $85.4 \pm 1.0$ / 144.0
& 2.43$\times$ \\
SALT
& $96.3 \pm 0.3$ / 67.3
& $84.0 \pm 1.3$ / 65.5
& $93.2 \pm 5.8$ / 64.9
& $\mathbf{89.8 \pm 0.8}$ / 66.6
& $90.8 \pm 1.9$ / 66.1
& 1.12$\times$ \\
\midrule
\lwm{}
& $\mathbf{97.7 \pm 0.8}$ / \textbf{58.1}
& $\mathbf{96.0 \pm 1.0}$ / \textbf{58.7}
& $\mathbf{95.3 \pm 0.8}$ / \textbf{60.0}
& $84.3 \pm 1.0$ / \textbf{60.3}
& $\mathbf{93.3 \pm 0.1}$ / \textbf{59.3}
& -- \\
\bottomrule
\end{tabular*}
}\par
  \caption{\textbf{Planning performance and efficiency across three training seeds.}
Each cell reports mean success rate $\pm$ standard deviation in percent alongside solve latency in milliseconds, where speedup is each baseline's mean latency divided by that of \lwm{}. LeWM\textsubscript{WEMReg} shares the LeWM architecture and latency.}\label{tab:planning}
  \end{table}

\fig{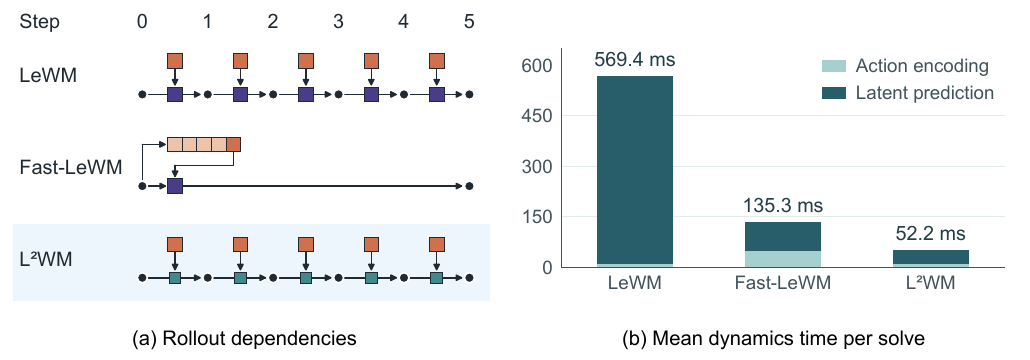}{\textbf{Recurrent prediction need not entail expensive sequential action processing.}
Dots denote states and squares denote prediction steps. Fast-LeWM predicts $\hat{\boldsymbol z}_5$ directly from $\boldsymbol z_0$ and the final action prefix in dark orange, whereas LeWM and \lwm{} update the state at each step. Bars show mean dynamics time across the four tasks from Table~\ref{tab:timing}.}

Under this shared protocol, Table~\ref{tab:planning} shows that \lwm{} reaches 93.3\% mean success at 59.3\,ms per solve with minimal cross-seed variance, outperforming every baseline on average in both accuracy and speed. Replacing SIGReg with WEMReg in LeWM lifts its mean success from 83.3\% to 85.8\%, yet \lwm{} still surpasses LeWM\textsubscript{WEMReg} by 7.5\,pp and Fast-LeWM by 7.9\,pp while running $9.66\times$ faster than LeWM and $2.43\times$ faster than Fast-LeWM. The accuracy gain therefore arises from the low-rank recurrent dynamics rather than the regularizer alone. Figure~\ref{fig:performance} and Table~\ref{tab:timing} trace the speedup to separating action encoding from state updates, as \lwm{} precomputes candidate action mixers in 9.2\,ms in parallel and spends 43.0\,ms on five recurrent low-rank steps, compared with 559.8\,ms of sequential transformer rollouts in LeWM.

The largest gains over LeWM and Fast-LeWM appear when action effects shift after intermediate state changes. On Cube \citep{ogbench}, where gripper motion acts differently before and after grasping, \lwm{} outperforms both LeWM variants by over 21\,pp and Fast-LeWM by 17.1\,pp, with Table~\ref{tab:difficulty} in Appendix~\ref{app:planning} confirming that these gains concentrate on episodes starting outside the goal region. SALT leads overall on Cube while \lwm{} leads all baselines on TwoRoom, PushT \citep{diffusion}, and Reacher \citep{dmc}. Because both LeWM variants are also recurrent yet trail on every task, recurrence alone does not explain these gains, motivating the subspace interventions in Section~\ref{sec:adapt}.

\fig{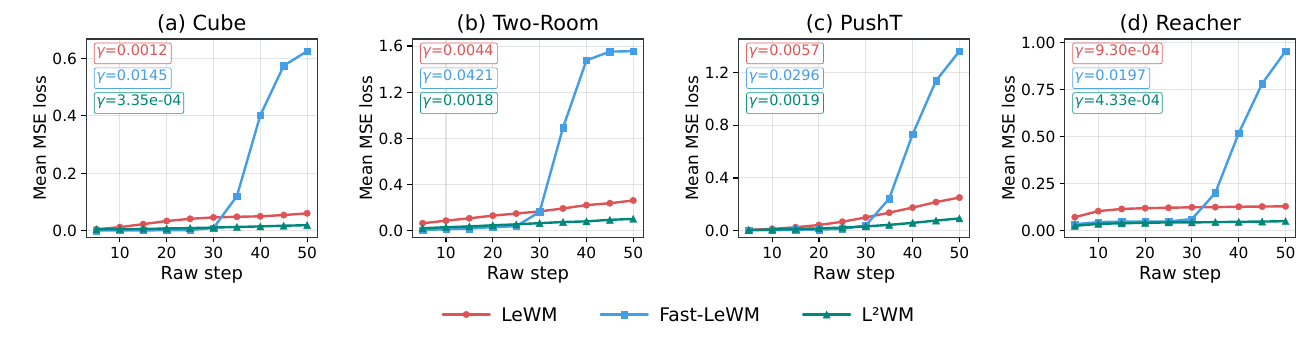}{\textbf{Recurrent low-rank rollouts extrapolate smoothly beyond the training horizon.}
Mean raw per-coordinate latent MSE across 1,024 disjoint 50-step logged trajectories spanning ten prediction steps at frameskip 5 in each model's frozen encoder space without replanning or CEM. Fast-LeWM predicts directly from $\boldsymbol z_0$ and the full action prefix and degrades sharply past step 30, whereas LeWM and \lwm{} roll out autoregressively. Slopes $\gamma$ come from linear fits over raw steps 5--50, as detailed in Appendix~\ref{app:model}.}

  \begin{table}[!htb]
  \centering
  {\small\setlength{\tabcolsep}{4pt}%
\begin{tabular*}{\linewidth}{@{\extracolsep{\fill}}lccccc@{}}
\toprule
Open loop (\%) $\uparrow$ & TwoRoom & PushT & Reacher & Cube & Mean \\
\midrule
PLDM
& $82.1 \pm 1.5$ & $73.5 \pm 1.3$ & $54.2 \pm 2.4$ & $52.7 \pm 1.3$ & $65.6 \pm 0.8$ \\
LeWM\textsubscript{SIGReg}
& $69.2 \pm 2.8$ & $66.3 \pm 1.0$ & $55.0 \pm 2.3$ & $57.2 \pm 1.0$ & $61.9 \pm 1.0$ \\
LeWM\textsubscript{WEMReg}
& $90.5 \pm 1.8$ & $88.7 \pm 2.0$ & $57.0 \pm 3.1$ & $60.7 \pm 1.9$ & $74.2 \pm 1.3$ \\
Fast-LeWM
& $81.2 \pm 0.3$ & $54.5 \pm 4.0$ & $37.3 \pm 2.5$ & $59.0 \pm 1.3$ & $58.0 \pm 1.8$ \\
SALT
& $98.3 \pm 0.5$ & $73.8 \pm 2.8$ & $57.0 \pm 3.3$ & $\mathbf{80.8 \pm 1.3}$ & $77.5 \pm 0.6$ \\
\midrule
\lwm{}
& $\mathbf{98.5 \pm 0.8}$ & $\mathbf{90.3 \pm 2.4}$ & $\mathbf{59.7 \pm 2.0}$ & $74.5 \pm 1.0$ & $\mathbf{80.8 \pm 0.6}$ \\
\bottomrule
\end{tabular*}%
}\par
  \caption{\textbf{\lwm{} leads in ten-step open-loop planning across three training seeds.}
Mean success rate $\pm$ standard deviation in percent over the same open-loop solve without replanning.}\label{tab:open_loop}
  \end{table}

Higher speed also pairs with stronger extrapolation beyond the five-step training horizon. On 1,024 disjoint 50-step logged trajectories per task, Figure~\ref{fig:open_loop} shows Fast-LeWM's direct prefix predictor diverging sharply past step 30, whereas autoregressive rollouts grow linearly and \lwm{} achieves the lowest error slope on every task. Because raw MSE reflects encoder scale, Table~\ref{tab:logged} in Appendix~\ref{app:model} confirms that \lwm{} also maintains lower scale-normalized ten-step error than LeWM across all tasks. In ten-step open-loop planning without replanning, Table~\ref{tab:open_loop} shows \lwm{} reaching 80.8\% mean success across three seeds, surpassing every baseline on average and widening its margin to 22.8\,pp over Fast-LeWM and 6.6\,pp over LeWM\textsubscript{WEMReg}. Oracle fitting on Cube further quantifies grouping capacity, with four heads at $r=32$ keeping missed energy at 5.9\% versus 16.5\% for eight heads and 0.1\% ungrouped.

\subsection{State Dimension and Update Rank}
\label{sec:state_rank}

Low-rank local updates ask whether a WM needs a high-dimensional state at all, since coordinates that barely change in one step can still govern later contact. To separate state capacity from update rank, we freeze each trained encoder, refit predictors in nested PCA subspaces of dimension $d$, and vary $r$ independently under the same planning protocol, including a widened $d=32$ predictor matched in multiply-accumulate operations to $d=192$ at $r=32$, as detailed in Appendix~\ref{app:state_rank}.

Figure~\ref{fig:state_rank} confirms distinct roles for $d$ and $r$. On PushT at $d=192$, raising $r$ from 8 to 32 lifts success substantially with smaller returns at $r=64$ in Figure~\ref{fig:state_rank}(a). At matched computation and $r=32$, Figure~\ref{fig:state_rank}(b) shows $d=192$ improving PushT by 8.2\,pp and Cube by 5.2\,pp over $d=32$, whereas TwoRoom and Reacher show no reliable difference with 95\% intervals spanning zero. High-dimensional states alongside low-rank updates thus matter most when rich configuration governs contact.

\fig{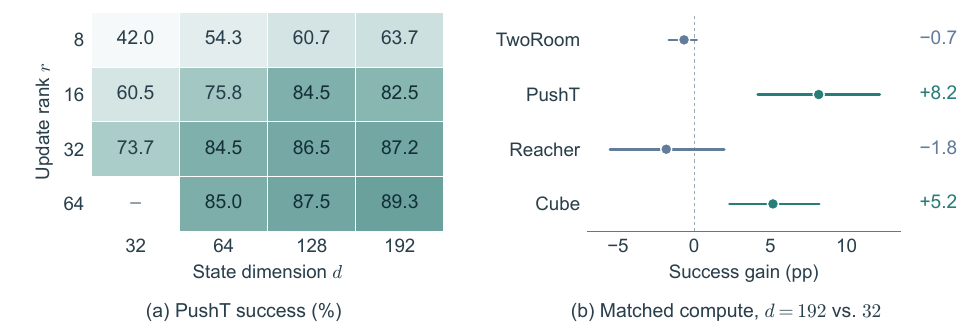}{\textbf{State dimension and update rank play different roles.}
(a) PushT planning success after refitting the predictor in nested PCA subspaces of a frozen encoder, averaging three training seeds on the same 200 cases, with blank cells denoting $r>d$. (b) Success difference between $d=192$ and $d=32$ at $r=32$ with predictor computation matched within 0.2\%, where whiskers indicate paired 95\% bootstrap intervals over episodes.}

\section{Mechanistic Analysis}\label{sec:mechanism}

\subsection{Role of Subspace Adaptation}\label{sec:adapt}
System-level benchmarks leave open whether adapting the update subspace aids planning independently of representation learning and sharpens action ranking among nearby outcomes \citep{actionselection}. We isolate both effects by intervening on the update directions of a trained \lwm{} at fixed weights, encoder, and CEM search draws.

Endpoint variation expands rapidly beyond one step, as Table~\ref{tab:branches} in Appendix~\ref{app:model} shows that endpoint rank nearly doubles or more across all tasks in both \lwm{} and LeWM. Separate branches also require distinct bases by step five, with a TwoRoom branch's own history missing 0.6\% of fifth-step energy versus 15.6\% for the initial basis and 20.5\% for a sibling branch, mirroring Section~\ref{sec:trajectory_geometry} as rollouts diverge.

At fixed weights, we lock rollout updates to the initial projector $P_0$ onto $\range(U_\psi(\boldsymbol h_0))$ and also test a length-matched control rescaling each projected update in $\R^d$ as $\boldsymbol v_{\mathrm{fixed}}=\norm{\boldsymbol v}\,P_0\boldsymbol v/\norm{P_0\boldsymbol v}$ with denominator clamped at $10^{-12}$, as detailed in Appendix~\ref{app:planning}. The first step is unchanged, and later states diverge once directions are modified.

  \begin{wraptable}{r}{0.65\linewidth}
  \centering
  \vspace{-6pt}
  {\small\setlength{\tabcolsep}{2pt}%
\begin{tabular*}{\linewidth}{@{\extracolsep{\fill}}lccccc@{}}
\toprule
CEM success (\%) $\uparrow$ & TwoRoom & PushT & Reacher & Cube & Mean \\
\midrule
Global, dense ($r$) & \textbf{97.5} & 81.0 & 79.0 & 71.5 & 82.3 \\
Global, grouped ($r$) & 82.0 & 56.0 & 72.5 & 62.0 & 68.1 \\
Start-fixed, projected & 96.0 & 91.0 & 95.5 & 77.0 & 89.9 \\
Start-fixed, length-matched & 93.0 & 90.0 & 92.5 & 74.5 & 87.5 \\
\lwm{} (adaptive) & 97.0 & \textbf{97.0} & \textbf{96.0} & \textbf{83.5} & \textbf{93.4} \\
\midrule
Paired gain (pp) & 4.0 & 7.0 & 3.5 & 9.0 & 5.9 \\
95\% interval & $[1.5,7.0]$ & $[3.5,11.0]$ & $[-1.0,8.4]$ & $[5.1,13.1]$ & $[4.0,7.8]$ \\
\bottomrule
\end{tabular*}%
}\par
  \caption{\textbf{Planning improves when the update directions can adapt along a rollout.}
Paired gains compare \lwm{} with the norm-preserving start-fixed control. The other three controls use direct projection.}\label{tab:lock}
  \vspace{-4pt}
  \end{wraptable}
Adapting the update directions raises mean planning success in Table~\ref{tab:lock} by 5.9\,pp over the length-matched start-fixed control, improving every task with 54 paired episodes favoring adaptation versus 7 for fixed directions. Figure~\ref{fig:mechanism} in Appendix~\ref{app:planning} shows paired rollouts where the start-fixed planner reaches the TwoRoom doorway or Cube block yet fails the turn or lift. With identical representations, weights, and step lengths, this gap isolates directional adaptation.

This benefit depends on the learned geometry. On TwoRoom, dense global projection slightly edges out \lwm{} in Table~\ref{tab:lock} because Table~\ref{tab:encoders} in Appendix~\ref{app:geometry} shows \lwm{}'s sharing cost drops nearly to zero, aligning translations globally. On PushT, Reacher, and Cube, adaptive updates beat dense global projection by 12 to 17\,pp, with Reacher gaining 17\,pp despite a 1.8\,pp missed-energy gap, showing variance retention alone does not capture action selection.

  \begin{wraptable}{r}{0.66\linewidth}
  \centering
  \vspace{-6pt}
  {\small\setlength{\tabcolsep}{2pt}%
\begin{tabular*}{\linewidth}{@{\extracolsep{\fill}}llccccc@{}}
\toprule
Metric (\%) & Update & TwoRoom & PushT & Reacher & Cube & Mean \\
\midrule
Near-goal pairs $\uparrow$ & Fixed & 74.6 & 67.4 & 78.2 & 60.1 & 70.1 \\
 & Adaptive & \textbf{81.0} & \textbf{69.6} & \textbf{79.3} & \textbf{61.8} & \textbf{72.9} \\
\midrule
Top-5 overlap $\uparrow$ & Fixed & 61.9 & 43.3 & 61.9 & 31.0 & 49.5 \\
 & Adaptive & \textbf{72.1} & \textbf{47.9} & \textbf{63.1} & \textbf{35.4} & \textbf{54.6} \\
\midrule
Relative regret $\downarrow$ & Fixed & 6.1 & 12.1 & 2.4 & 32.3 & 13.2 \\
 & Adaptive & \textbf{2.3} & \textbf{8.3} & \textbf{2.0} & \textbf{24.8} & \textbf{9.3} \\
\bottomrule
\end{tabular*}%
}
\par
  \caption{\textbf{Adapting the update directions improves five-step action ranking.}
Ranking 224 sequences against 32 held-out goals at 96 states per task under identical weights with and without length-matched start-fixed projection.}\label{tab:action_ranking}
  \vspace{-4pt}
  \end{wraptable}
To connect subspace adaptation to action ranking, note that for endpoints $\boldsymbol y,\boldsymbol y'$ and goal $\boldsymbol g$, $\sq{\boldsymbol y-\boldsymbol g}-\sq{\boldsymbol y'-\boldsymbol g}=(\boldsymbol y-\boldsymbol y')^\top(\boldsymbol y+\boldsymbol y'-2\boldsymbol g)$, so even a low-variance direction can flip near-goal rankings. Against encoded simulator outcomes on identical candidates and goals, where one-step predictions match, adaptation raises mean five-step top-5 overlap by 5.1\,pp and lowers relative regret across all four tasks in Table~\ref{tab:action_ranking}, including among the 22 closest candidates.

Across initial states, $\varepsilon_{\mathrm{path}}$ from Eq.~\eqref{eq:epath} correlates with five-step top-5 gains on TwoRoom, PushT, and Cube, with Spearman $\rho$ from 0.59 to 0.77, but not on Reacher at $\rho=-0.15$. Equalizing candidate error lengths at fixed error directions reverses the mean top-5 advantage to $-2.0$\,pp in Appendix~\ref{app:error_matching}, showing adaptation improves ranking through both error magnitude and structure.

\subsection{Decomposition of Remaining Prediction Error}\label{sec:error}
The low-rank structure separates subspace selection from coordinate prediction. Collecting centered ground-truth and predicted responses at state $i$ in \lwm{} coordinates into $Y_i$ and $\hat Y_i$, and letting $P_i$ project orthogonally onto $\range(U_\psi(\boldsymbol h_t))$, Eq.~\eqref{eq:action} gives $P_i\hat Y_i=\hat Y_i$ and orthogonality yields
\begin{equation}\label{eq:split}
 \fr{Y_i-\hat Y_i}=\fr{Y_i-P_iY_i}
 +\fr{P_iY_i-\hat Y_i}.
\end{equation}

This basis-invariant split separates omitted response directions from within-subspace coordinate error. Table~\ref{tab:writer} confirms strong state dependence, as swapping subspaces across states sharply raises missed energy. Under true history, 71.0\% to 92.2\% of centered error lies inside the learned subspace, making coordinate error dominant, while Cube leaves room for better subspace selection.

\subsection{Effect of Joint State-Action Coordinate Prediction}\label{sec:coefficients}
  \begin{wraptable}{r}{0.58\linewidth}
  \centering
  \vspace{-6pt}
  {\small\setlength{\tabcolsep}{2pt}%
\begin{tabular*}{\linewidth}{@{\extracolsep{\fill}}lrrrr@{}}
\toprule
Measure & TwoRoom & PushT & Reacher & Cube \\
\midrule
Missed by best grouped basis & 0.1 & 0.9 & 0.1 & 5.9 \\
Missed by learned basis & 0.7 & 6.8 & 0.3 & 21.1 \\
Missed after swapping bases & 33.5 & 67.3 & 60.1 & 66.7 \\
\addlinespace[3pt]
Error inside the learned space & 7.5 & 26.1 & 3.1 & 51.6 \\
Total error & 8.3 & 32.9 & 3.3 & 72.6 \\
Share of error inside & 91.3 & 79.3 & 92.2 & 71.0 \\
\bottomrule
\end{tabular*}%
}

\par
  \caption{\textbf{Most centered response error lies inside the learned update space.}
Errors are percentages of response energy. The oracle grouped basis uses $r/H$ directions per head. Swapping averages over 95 other states. The last row reports the fraction of total error due to within-subspace error.}\label{tab:writer}
  \vspace{-4pt}
  \end{wraptable}
Because coordinate error dominates Eq.~\eqref{eq:split}, decoupling $D_\theta(\boldsymbol a_t)$ from history could hurt planning. Freezing $E_\omega$ and $U_\psi$, we compare refitted $D_\theta(\boldsymbol a_t)V_\phi(\boldsymbol h_t)\boldsymbol z_t$ against a parameter-matched joint multilayer perceptron (MLP) $g_\eta(\boldsymbol h_t,\boldsymbol a_t)$ predicting all $r$ coordinates together. In Table~\ref{tab:refits} in Appendix~\ref{app:refits}, the joint MLP cuts one-step centered error substantially on both TwoRoom and PushT, yet fails to improve five-step PushT error and yields negligible planning changes of $+1.0$\,pp on TwoRoom and $-1.8$\,pp on PushT with 95\% intervals spanning zero. Echoing findings that one-step fidelity poorly predicts planning \citep{fidelity}, joint conditioning offers no planning gain over parallel action precomputation.

\section{Related Work}
Latent planners evaluate trajectories without pixel decoding \citep{planet}. Joint-embedding WMs \citep{ijepa,vjepa} predict latent features on frozen \citep{dinoWM} or end-to-end encoders \citep{lewm}, trading recurrent updates in LeWM against endpoint prediction in Fast-LeWM \citep{fastlewm}. Recent work studies action-relevant distinctions and why one-step fidelity diverges from planning \citep{adwm,phylatent,fidelity,actionselection}, which we complement by linking local geometry to fast recurrent dynamics.

Locally linear latent dynamics have long supported visual control \citep{watter,banijamali,solar}, alongside bilinear action modulation \citep{oh,bwm} and operator-structured WMs such as LEON and SALT \citep{leon,salt}. MuLO extends this lineage with a history-conditioned low-rank update subspace shared across candidate actions and a precomputed cross-head mixer tailored to parallel CEM.

Local PCA and reduced-order modeling approximate nonlinear dynamics via local subspaces \citep{localpca,rom}. Related WMs separate dynamics from static context in LRC-JEPA and DDP-WM \citep{lrc,ddp}, anchor residuals in AMODE \citep{amode}, or use low-rank carriers \citep{carrier}. \lwm{} instead preserves the full recurrent state via a residual connection and restricts only the update.

\section{Discussion and Limitations}
Our findings decouple state retention from choosing update directions and predicting coordinates inside them, while showing that missed energy tracks discarded response variance rather than goal-directed ranking. Global sharing cost overstates adaptation needs when trajectories stay inside one region, whereas joint training can nearly align transitions globally on TwoRoom yet yield large planning gaps from small missed-energy differences on Reacher. Together with error-length matching, this leaves open how to allocate update rank toward action-discriminative directions.

Our geometric study covers four simulated visual control benchmarks and measures response variance rather than intrinsic reachable manifold dimension. Although MuLO accommodates both mean displacement and action-dependent variation within its adaptive update subspace, a fixed rank budget may limit capacity in environments with more complex local dynamics, leaving how required update rank scales with environment complexity open.

\section{Conclusion}
An effective WM need not tie state dimensionality to the dimensionality of its immediate dynamics. Counterfactual probes across four benchmarks show that action-induced latent responses occupy low-dimensional, state-dependent subspaces whose adaptation along a rollout governs planning accuracy. Factoring transitions into a history-conditioned low-rank update subspace and a parallel action mixer lets a recurrent WM retain rich state information, extrapolate beyond the training horizon, and accelerate sampling-based search.
\label{mainend}

\clearpage
\bibliographystyle{plainnat}
\bibliography{references}

\clearpage
\appendix
\section{Geometry of Alternative Actions}\label{app:geometry}

\subsection{Counterfactual Simulator Probes and Dimension Estimates}
We measure local latent geometry in TwoRoom, PushT, Reacher, and single-object Cube \citep{lewm,swm,diffusion,dmc,ogbench}. For each task, we shuffle episodes with at least 32 frames, sample one reset state from each of the first 96 episodes, and restore simulator positions and velocities before executing 256 valid five-control action blocks drawn from other episodes. Figure~\ref{fig:scenes} visualizes the first reset state, successor pixel variance, and held-out subspace measurements.

\fig{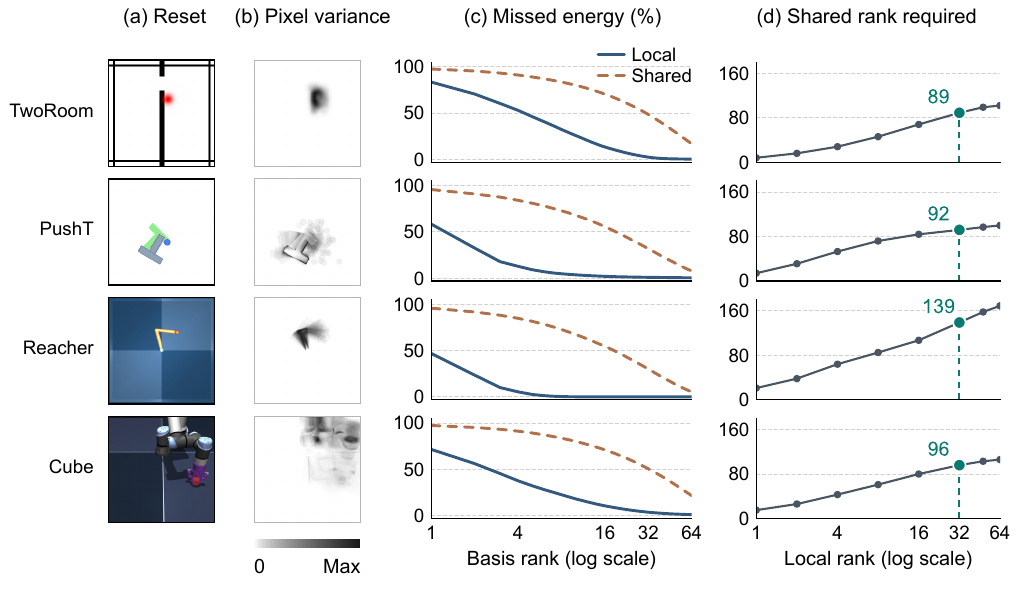}{\textbf{Local and shared response geometry across four simulators.}
Pixel variance across 256 successors is scaled separately by task using a power of 0.69 for visibility. Curves report held-out missed energy and the minimum shared rank needed to match a local basis, granting the shared basis access to test outcomes. Markers indicate the configured local rank $r$.}

A single observed transition cannot establish low-rank action responses because for any nonzero state $\boldsymbol z$ and displacement $\boldsymbol x$, the rank-one map $\boldsymbol x\boldsymbol z^\top/\sq{\boldsymbol z}$ sends $\boldsymbol z$ to $\boldsymbol x$ exactly. We therefore compute global state covariance from 2,048 centered embeddings drawn from disjoint episodes, and estimate local covariance at reset state $i$ from the matrix $Y_i\in\R^{d\times m}$ of centered displacements across $m$ probed actions as $C_i=\frac{1}{m}Y_iY_i^\top$. With $K_r(C)$ denoting the sum of the $r$ largest eigenvalues of $C$, we define
\[
 r_{95}(C)=\min\{r: K_r(C)\geq0.95\tr C\},
\]
averaging local dimensions across the 96 reset states per task. The pooled response covariance averages the state-centered covariances rather than centering successor states globally. For Figure~\ref{fig:hero}, we fit a shared two-dimensional PCA plane on 128 pose-centered responses from each of the first three Reacher poses and plot the remaining 128 held-out responses per pose.

\subsection{Held-Out Subspaces, Mean Displacement, and Representations}
To avoid overfitting to probed actions, we fit each local rank-$r$ projector $P_i$ on the first 128 actions and evaluate it on the covariance $C_i'$ of the remaining 128 actions. Granting the shared basis oracle access to held-out responses, we compute the minimum shared rank matching local variance retention,
\[
 w^\star=\min\left\{w:\ \tail_w(\E_i C_i')\leq
 \E_i\tr\big((I-P_i)C_i'\big)\right\}.
\]
At $r=32$, local bases outperform the rank-matched shared basis at all 384 reset states and miss at most 3.8\% of response energy in every task. Table~\ref{tab:actions} confirms the same result under reversed splits and when evaluating bases fitted on all 256 logged blocks against 256 uniform random blocks in $[-1,1]$. On the 128/128 splits, comparing a $p$-dimensional local subspace against per-state affine regression from the $p$-dimensional control vector separates response rank from linear action predictability. For basis transfer in Figure~\ref{fig:geometry}(c), we compare a projector from the visually nearest initial embedding against the average over 48 opposite-parity donors using 4,000 bootstrap resamples over states and held-out actions, where the lower 95\% bound on the local advantage exceeds 27\,pp across tasks.

  \begin{table}[!htb]
  \centering
  \small\dataTable{12}{llNNNN}{
\toprule
Test & Measure & TwoRoom & PushT & Reacher & Cube \\
\midrule
Uniform actions & Local error & 0.8 & 2.0 & $<0.1$ & 3.7 \\
 & Shared error & 49.3 & 35.8 & 31.3 & 51.6 \\
\addlinespace[3pt]
Logged actions & Action dimension $p$ & 10 & 10 & 10 & 25 \\
 & Projection error & 25.9 & 3.7 & 0.2 & 5.7 \\
 & Affine prediction error & 87.0 & 52.2 & 31.6 & 83.2 \\
\addlinespace[3pt]
Shared width & Original split & 89 & 92 & 139 & 96 \\
 & Reversed split & 88 & 94 & 104 & 99 \\
\bottomrule
}
\par
  \caption{\textbf{Local subspaces generalize to uniformly sampled actions.}
Missed energy is reported as a percentage of response variance. Uniform-action tests use $r$ directions, and logged-action comparisons use $p$ directions where $p$ is the dimension of an action block. Shared widths match $r$ local directions.}\label{tab:actions}
  \end{table}

Because MuLO confines the full residual update to a rank-$r$ subspace, Table~\ref{tab:mean_displacement} evaluates how well centered local subspaces and learned \lwm{} update subspaces capture mean displacement across the 96 reset states per task. Rank-32 local PCA subspaces fitted strictly to centered responses capture 98.37\% to 99.99\% of held-out mean-displacement energy in LeWM and 99.80\% to 99.98\% in \lwm{}. In learned \lwm{} update subspaces, mean displacement accounts for 15.18\% to 24.13\% of total update energy, yet the learned subspaces capture 91.38\% to 99.81\% of it and miss at most 1.80\% of total energy on the mean, so full projection loss remains at or below centered projection loss, consistent with Table~\ref{tab:writer}.

  \begin{table}[!htb]
  \centering
  \small\dataTable{10}{lNNNN}{
\toprule
Metric (\%) & TwoRoom & PushT & Reacher & Cube \\
\midrule
\multicolumn{5}{l}{\textbf{Local PCA subspaces}} \\
\addlinespace[2pt]
Mean capture (LeWM) & 98.37 & 99.76 & 99.99 & 99.69 \\
Mean capture (\lwm{}) & 99.98 & 99.80 & 99.98 & 99.86 \\
\midrule
\multicolumn{5}{l}{\textbf{Learned update subspaces (\lwm{})}} \\
\addlinespace[2pt]
Mean share of total energy & 24.13 & 19.74 & 15.18 & 20.86 \\
Mean capture & 99.81 & 95.05 & 99.61 & 91.38 \\
Missed mean energy & 0.04 & 0.98 & 0.06 & 1.80 \\
\addlinespace[2pt]
Centered projection loss & 0.72 & 6.83 & 0.26 & 21.07 \\
Full projection loss & 0.59 & 6.46 & 0.28 & 18.47 \\
\bottomrule
}
\par
  \caption{\textbf{Mean displacement lies largely within local response subspaces.}
The upper block evaluates rank-32 subspaces fitted to centered responses using 128 actions and tested on 128 held-out actions. The lower block evaluates the learned update subspaces of \lwm{} using all 256 actions. Results are aggregated over 96 simulator states per task.}\label{tab:mean_displacement}
  \end{table}

Table~\ref{tab:encoders} repeats the held-out counterfactual comparison across seven representations on identical images and actions. The RGB baseline applies a fixed Gaussian projection to 192 dimensions over $4\times4$ patch means, Random ViT uses an untrained \lwm{} backbone, and DINOv2 ViT-S/14 \citep{dinov2} and LeWM CLS use 384- and 192-dimensional class tokens.

  \begin{table}[!htb]
  \centering
  \small\dataTable{10}{lNNNN}{
\toprule
Representation & TwoRoom & PushT & Reacher & Cube \\
\midrule
RGB & 25.6 & 33.8 & 42.7 & 18.7 \\
Random ViT & 0.1 & 1.5 & 0.9 & $-0.4$ \\
DINOv2 & 3.3 & 9.3 & 11.8 & 9.3 \\
LeWM CLS & 5.3 & 8.5 & 4.9 & 9.7 \\
LeWM & 46.1 & 30.9 & 30.1 & 46.9 \\
Fast-LeWM & 23.4 & 28.1 & 12.5 & 18.9 \\
\lwm{} & 0.1 & 11.9 & 1.8 & 25.1 \\
\bottomrule
}
\par
  \caption{\textbf{The learned representation shapes the benefit of local subspaces.}
Entries report shared minus local missed energy (pp) on held-out actions at rank $r$.}\label{tab:encoders}
  \end{table}

\section{Model, Training, and Rollout Diagnostics}\label{app:model}

\subsection{Architecture and Optimization}
Under the main configuration from Section~\ref{sec:planning}, we set $d=192$, $r=32$, $H=4$, $L=3$, $K=5$, each head reads $r/H=8$ features from $d/H=48$ channels and writes back into the same group, reducing residual multiply-accumulate operations from $d^2=36{,}864$ to $2dr/H+r^2=4{,}096$. The visual encoder is a 12-layer ViT-Tiny on ImageNet-normalized $224\times224$ images followed by a projection.

The history vector $\boldsymbol h_t\in\R^{Ld}$ concatenates $L=3$ states, padded at rollout boundaries by repeating $\boldsymbol z_0$. Both $U_\psi$ and $V_\phi$ use an $Ld\to d\to dr/H$ MLP with a fused first projection. The action encoder $D_\theta$ maps the flattened five-control block through a SiLU hidden layer into an $r\times r$ matrix scaled by $4/(r\sqrt d)$, with zero-initialized output weights and biases so training starts at the identity map. We train encoder and predictor jointly for ten epochs with WEMReg weight $\lambda=3$ on 90\% of episode starts with at least one five-control block, AdamW with linear warmup to peak learning rate $5\times10^{-5}$, cosine decay, weight decay $10^{-3}$, gradient-norm clipping at 1.0.

\subsection{WEMReg}
In each batch, WEMReg samples 1,024 uniform unit directions on the sphere and reuses them across rollout frames. For one frame and direction, let $\boldsymbol x$ be the sorted projections of the $B$ batch embeddings and let $b_j=B\int_{(j-1)/B}^{j/B}\Phi^{-1}(u)\,du$ ($j=1,\ldots,B$) be the interval mean quantiles of the standard Gaussian CDF $\Phi$. The closed-form squared Wasserstein-2 distance is \citep{ot,atlas}
\[
 W_2^2=\operatorname{MSE}(\boldsymbol x,\boldsymbol b)+1-\sq{\boldsymbol b}/B,
\]
averaged across directions and all rollout frames including the initial embedding.

\subsection{Oracle Grouped Bases and Learned Subspaces}
For Table~\ref{tab:writer}, we compute orthonormal bases for $\range(U_\psi(\boldsymbol h_t))$ via thin QR factorization across the 96 reset states per task. For a block-diagonal rank-$r$ projector $P_i=\operatorname{diag}(P_{i,1},\ldots,P_{i,H})$ with per-head rank $r/H$ and covariance diagonal blocks $C_i^{(hh)}$, we have $\tr(P_i C_i)=\sum_{h=1}^{H}\tr(P_{i,h}C_i^{(hh)})$, so the oracle grouped basis takes the leading $r/H$ eigenvectors of each diagonal block. All squared energies in Table~\ref{tab:writer} are aggregated across states and 256 centered actions before forming ratios, and the coordinate error share equals the coordinate-error term in Eq.~\eqref{eq:split} divided by total centered response error.

\subsection{Open-Loop Prediction and Multi-Step Rollout Extrapolation}
We evaluate open-loop logged-trajectory prediction on $N=1{,}024$ trajectories drawn from disjoint episodes per environment using identical observations and logged real actions across models over 50 raw environment steps, with only the initial observation provided and no CEM search. LeWM and \lwm{} roll out autoregressively via $\hat{\boldsymbol z}_{t+1}=F(\hat{\boldsymbol h}_t,\boldsymbol a_t)$, whereas Fast-LeWM predicts each future state directly from the initial embedding and full action prefix via $\hat{\boldsymbol z}_k=F(\boldsymbol z_0,\boldsymbol a_{0:k-1})$, isolating prefix-length extrapolation beyond the five-step training horizon. For Figure~\ref{fig:open_loop}, each model encodes the true future observations with its own frozen encoder $E$ and we compute raw per-coordinate latent MSE
\[
 \mathcal E(k) = \frac{1}{Nd}\sum_{i=1}^{N}\sq{\hat{\boldsymbol z}_k^{(i)}-E(\boldsymbol o_k^{(i)})},
 \qquad N=1{,}024,\ d=192.
\]
We fit $\mathcal E(t)\approx\gamma t+b$ by least squares across the ten prediction times $t\in\{5,10,\ldots,50\}$ to obtain the mean error growth rate $\gamma$ per raw step, giving $0.00118$, $0.00438$, $0.00567$, and $0.00093$ for LeWM, $0.01452$, $0.04206$, $0.02964$, and $0.01968$ for Fast-LeWM, and $0.00034$, $0.00180$, $0.00192$, and $0.00043$ for \lwm{} on Cube, TwoRoom, PushT, and Reacher. Because raw MSE depends on each encoder's latent scale, Table~\ref{tab:logged} also reports static-normalized error $\epsilon_T=\operatorname{MSE}(\hat{\boldsymbol z}_T,\boldsymbol z_T)/\operatorname{MSE}(\boldsymbol z_0,\boldsymbol z_T)$ averaged over trajectories and coordinates, where Reacher's relative error falls between steps five and ten as the static denominator grows.

  \begin{table}[!htb]
  \centering
  \small\dataTable{26}{lNNNNNNNNNNNN}{
\toprule
 & \multicolumn{3}{c}{TwoRoom} & \multicolumn{3}{c}{PushT} & \multicolumn{3}{c}{Reacher} & \multicolumn{3}{c}{Cube} \\
\cmidrule(lr){2-4}\cmidrule(lr){5-7}\cmidrule(lr){8-10}\cmidrule(lr){11-13}
Model and metric & $1$ & $5$ & $10$ & $1$ & $5$ & $10$ & $1$ & $5$ & $10$ & $1$ & $5$ & $10$ \\
\midrule
LeWM, relative & 4.7 & 7.7 & 13.1 & 4.2 & 4.8 & 13.3 & 14.5 & 8.4 & 7.6 & \textbf{1.6} & 3.0 & 4.4 \\
\lwm{}, relative & \textbf{3.8} & \textbf{3.0} & \textbf{4.9} & \textbf{4.0} & \textbf{1.8} & \textbf{5.1} & \textbf{11.2} & \textbf{4.5} & \textbf{3.7} & 1.9 & \textbf{0.7} & \textbf{1.3} \\
\lwm{}, MSE & 0.022 & 0.056 & 0.103 & 0.006 & 0.024 & 0.094 & 0.027 & 0.045 & 0.051 & 0.005 & 0.009 & 0.020 \\
\bottomrule
}
\par
  \caption{\textbf{Logged-trajectory prediction at five and ten steps.}
Columns report horizons in model steps. Relative error is $100\epsilon_T$, and MSE averages across the 192 latent coordinates.}\label{tab:logged}
  \end{table}

To track multi-step endpoint rank across branches from one start, we extend each five-control probe by 20 subsequent controls from its source episode, compute $r_{95}$ over the 256 endpoints every five controls, and compare uncentered fifth-step missed energy across own, initial, and the other 255 sibling histories, summarized in Table~\ref{tab:branches}.

  \begin{table}[!htb]
  \centering
  \small\dataTable{12}{llNNNN}{
\toprule
Model & Measure & TwoRoom & PushT & Reacher & Cube \\
\midrule
LeWM & Rank at step 1 & 18.4 & 5.2 & 4.5 & 13.6 \\
 & Rank at step 5 & 43.6 & 15.9 & 16.5 & 27.9 \\
\addlinespace[3pt]
\lwm{} & Rank at step 1 & 4.4 & 4.2 & 3.1 & 8.6 \\
 & Rank at step 5 & 10.4 & 11.3 & 7.6 & 16.1 \\
\bottomrule
}
\par
  \caption{\textbf{Endpoint covariance acquires more directions over time.}
Effective ranks are averaged over the 96 reset states per task at step one and step five.}\label{tab:branches}
  \end{table}

\section{Coefficient Prediction in the Same Learned Space}\label{app:refits}
For Section~\ref{sec:coefficients}, we freeze $E_\omega$ and $U_\psi$ and compare the factorized product $D_\theta(\boldsymbol a_t)V_\phi(\boldsymbol h_t)\boldsymbol z_t$ against a joint MLP $g_\eta(\boldsymbol h_t,\boldsymbol a_t)$ fusing history. Both initialize to zero residual and have 1.20M trainable parameters. On disjoint splits of 4,096 training, 512 validation, and 1,024 test episodes, both train for 3,200 AdamW steps, tuning peak learning rate over $\{3\times10^{-4},10^{-3}\}$ on seed 17 and reusing it on seeds 43 and 79 with lowest-validation-error checkpoints, as Table~\ref{tab:refits} reports. Paired CEM evaluation averages each episode's outcome across the three seeds before bootstrapping. Across 10.8 million TwoRoom factorized candidate rollouts, 23 produce nonfinite costs and receive infinite cost, while all selected plans are finite.

  \begin{table}[!htb]
  \centering
  \small\dataTable{14}{lNNNNNN}{
\toprule
 & \multicolumn{3}{c}{TwoRoom} & \multicolumn{3}{c}{PushT} \\
\cmidrule(lr){2-4}\cmidrule(lr){5-7}
Model & 1-step error $\downarrow$ & 5-step error $\downarrow$ & Success $\uparrow$ & 1-step error $\downarrow$ & 5-step error $\downarrow$ & Success $\uparrow$ \\
\midrule
Product & 10.6 & 4.1 & 96.8 & 39.3 & \textbf{2.8} & \textbf{93.8} \\
Joint MLP & \textbf{5.5} & \textbf{3.5} & \textbf{97.8} & \textbf{25.6} & 3.0 & 92.0 \\
\midrule
Training seed & 17 & 43 & 79 & 17 & 43 & 79 \\
Product & 97.0 & 97.0 & 96.5 & \textbf{94.5} & 91.5 & \textbf{95.5} \\
Joint MLP & \textbf{98.5} & \textbf{98.0} & \textbf{97.0} & 92.5 & \textbf{93.0} & 90.5 \\
\addlinespace[3pt]
Gain (pp) & \multicolumn{3}{c}{1.0 $[-0.2,\,2.5]$} & \multicolumn{3}{c}{$-1.8$ $[-4.5,\,0.7]$} \\
\bottomrule
}
\par
  \caption{\textbf{Joint conditioning improves one-step response prediction, but not consistently planning.}
Top rows report mean one-step centered response error from Eq.~\eqref{eq:split}, five-step relative error, and planning success (\%) over three fits. Bottom rows report success by training seed and paired 95\% intervals for the gain over the factorized product.}\label{tab:refits}
  \end{table}

\section{Planning Protocol and Runtime}\label{app:planning}

\subsection{Evaluation Protocol and Success Criteria}
Each of the 200 paired planning episodes per task sets the goal 25 controls ahead of the initial state and retains the training marker in PushT. In Reacher, we correct a small systematic rendering offset against stored dataset frames by estimating a rounded median per-pixel RGB offset over 32 stored-and-rendered pairs and applying it wherever at least 24 pairs agree, clipping to valid RGB bounds. Controls are standardized with dataset statistics. Each CEM iteration evaluates 300 unclipped sequences, retaining the current mean as one candidate, using paired Gaussian draws across PLDM \citep{pldm}, both LeWM variants \citep{lewm,atlas}, Fast-LeWM \citep{fastlewm}, SALT \citep{salt}, and \lwm{}, refits each coordinate independently to the top 30 elites, and executes the unstandardized final mean. Tables~\ref{tab:planning} and~\ref{tab:open_loop} average across three training seeds, while the fixed-weight interventions and single-seed diagnostics in Tables~\ref{tab:difficulty} and~\ref{tab:timing} evaluate the primary seed. An episode succeeds if the physical state satisfies its threshold at any step during controls 1--50, namely goal distance below 16 pixels in TwoRoom, combined Euclidean position error below 40 with wrapped angle error below $\pi/9$ in PushT, absolute joint error below $0.075$\,rad in both Reacher joints, and 3D block distance at most $0.04$\,m in Cube.

\subsection{Fixed-Space Intervention Controls}
The global projection controls in Table~\ref{tab:lock} use leading eigenspaces of the uncentered second moment over 40,960 ground-truth increments from 4,096 disjoint episodes, retaining the top $r$ eigenvectors or top $r/H$ per diagonal block. Unlike the centered covariances in Section~\ref{sec:geometry}, these uncentered second moments retain the mean displacement to match the full residuals modified during intervention. The start-fixed control holds the initial update subspace projector $P_0$ constant along each rollout. Its length-matched variant in Section~\ref{sec:adapt} rescales each projected update in the full $d$-dimensional latent space rather than per head as
\[
 \boldsymbol v_{\mathrm{fixed}}
 =
 \frac{\norm{\boldsymbol v}}
      {\max\{\norm{P_0\boldsymbol v},\,\delta\}}
 P_0\boldsymbol v,
 \qquad \delta=10^{-12},
\]
so an exactly zero projection yields a zero update while $\norm{P_0\boldsymbol v}\geq 10^{-12}$ preserves the original update norm. Figure~\ref{fig:mechanism} illustrates paired rollouts under adaptive and length-matched start-fixed directions on TwoRoom and Cube.

\fig{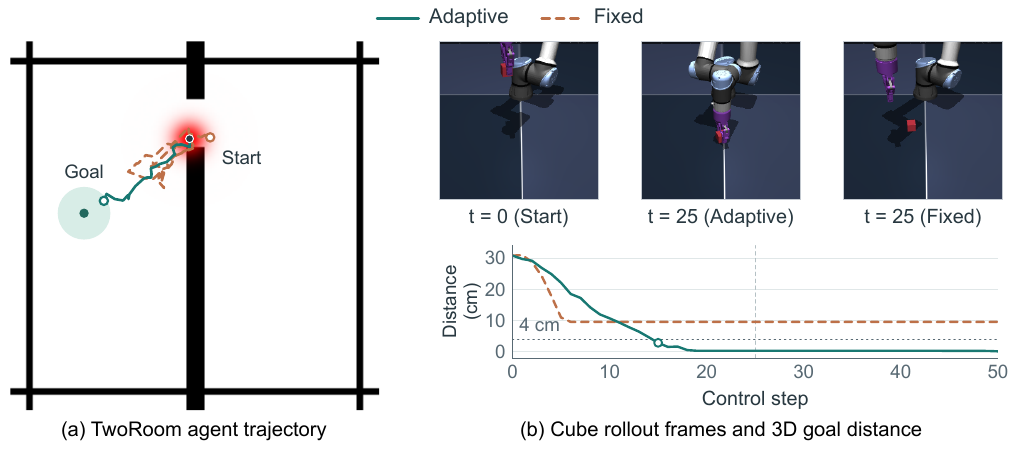}{\textbf{Paired examples of planning with fixed and adaptive update directions.}
Both planners use paired search draws. TwoRoom paths end at first hit or timeout. Among Cube cases where only adaptation succeeds, the example shows the earliest hit staying within 4\,cm through step 50. Frames show steps 0 and 25. Across tasks, 54 cases favor adaptation and 7 favor fixed directions.}

\subsection{Statistical Comparisons, Replanning, and Runtime}
Paired confidence intervals use 10,000 stratified bootstrap resamples of episodes within each task, weighting tasks equally. Across 7.2 million open-loop candidate evaluations, 134 nonfinite scores are assigned infinite cost, and all 800 selected plans have finite scores. At a matched budget of 90,000 model transitions, Table~\ref{tab:difficulty} and Figure~\ref{fig:failures} compare one ten-step open-loop solve against two five-step replanned solves, where replanning improves mean success by 12.0\,pp with a paired 95\% confidence interval from 9.6 to 14.4\,pp, with 72 of the 96 net additional successes on Reacher.

  \begin{table}[!htb]
  \centering
  \small\dataTable{12}{llNNNN}{
\toprule
Protocol & Model & TwoRoom & PushT & Reacher & Cube \\
\midrule
First 25 controls & LeWM & 77.0 & 88.5 & 59.5 & 62.5 \\
 & Fast-LeWM & 85.0 & 92.5 & \textbf{64.0} & 64.5 \\
 & \lwm{} & \textbf{95.5} & \textbf{95.0} & 61.5 & \textbf{83.5} \\
\addlinespace[3pt]
50 controls, open loop & \lwm{} & \textbf{99.0} & 93.0 & 60.0 & 73.5 \\
50 controls, replan & \lwm{} & 97.0 & \textbf{97.0} & \textbf{96.0} & \textbf{83.5} \\
\addlinespace[3pt]
Outside goal at start & Cases & 187 & 196 & 197 & 126 \\
 & LeWM & 82.4 & 92.3 & 90.4 & 42.1 \\
 & Fast-LeWM & 86.6 & 94.9 & 95.4 & 46.8 \\
 & \lwm{} & \textbf{96.8} & \textbf{96.9} & \textbf{95.9} & \textbf{73.8} \\
\bottomrule
}
\par
  \caption{\textbf{Replanning improves robustness at an equal transition budget.}
Success rates (\%) after one plan and after 50 controls with or without replanning. Two shorter solves gain 36\,pp on Reacher and lose 2\,pp on TwoRoom.}\label{tab:difficulty}
  \end{table}

\fig{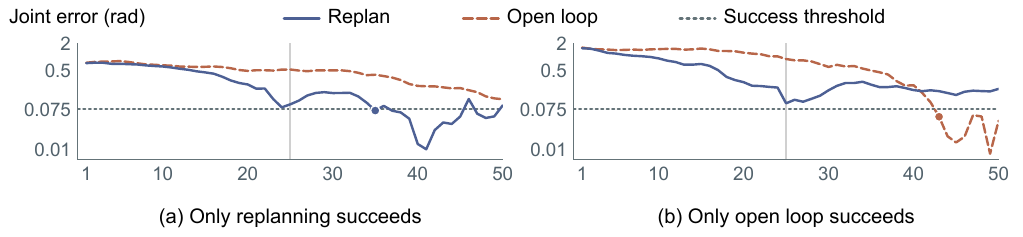}{\textbf{Illustrative Reacher failures at equal transition budgets.}
Maximum absolute joint error versus control step, with dots marking first hits. Among 73 replan-only successes, 45 first succeed after replanning at step 25. The examples show the first such case and the sole reverse case. Both strategies succeed on 119 starts and fail on seven.}

Wall-clock latencies are timed on one NVIDIA A100 GPU after three warm-up solves, measuring synchronized search from cached embeddings through plan generation. Table~\ref{tab:timing} separates action encoding and prediction via CUDA events in a replay alongside total latency including image encoding.

  \begin{table}[!htb]
  \centering
  \small\dataTable{26}{lNNNNNNNNNNNN}{
\toprule
 & \multicolumn{3}{c}{TwoRoom} & \multicolumn{3}{c}{PushT} & \multicolumn{3}{c}{Reacher} & \multicolumn{3}{c}{Cube} \\
\cmidrule(lr){2-4}\cmidrule(lr){5-7}\cmidrule(lr){8-10}\cmidrule(lr){11-13}
Model & Action & Predict & Other & Action & Predict & Other & Action & Predict & Other & Action & Predict & Other \\
\midrule
LeWM & 9.4 & 556.5 & 4.7 & 9.8 & 560.6 & 0.5 & 9.5 & 561.4 & 3.1 & 9.8 & 560.8 & 3.5 \\
Fast-LeWM & 49.2 & 86.9 & 7.7 & 48.8 & 86.2 & 8.3 & 49.1 & 85.8 & 9.0 & 49.0 & 86.4 & 9.5 \\
\lwm{} & 8.9 & 42.5 & 6.7 & 9.2 & 43.0 & 6.4 & 9.3 & 43.2 & 7.5 & 9.3 & 43.5 & 7.6 \\
\midrule
Model & Image & Solve & Total & Image & Solve & Total & Image & Solve & Total & Image & Solve & Total \\
LeWM & 9.6 & 570.5 & 580.1 & 9.9 & 570.9 & 580.7 & 10.0 & 574.0 & 584.0 & 10.3 & 574.0 & 584.3 \\
Fast-LeWM & 9.7 & 143.8 & 153.5 & 9.8 & 143.3 & 153.1 & 10.4 & 143.9 & 154.3 & 11.6 & 144.9 & 156.5 \\
\lwm{} & 9.7 & \textbf{58.1} & \textbf{67.8} & 9.8 & \textbf{58.7} & \textbf{68.4} & 10.4 & \textbf{60.0} & \textbf{70.3} & 11.1 & \textbf{60.3} & \textbf{71.4} \\
\midrule
Solves & \multicolumn{3}{c}{TwoRoom} & \multicolumn{3}{c}{PushT} & \multicolumn{3}{c}{Reacher} & \multicolumn{3}{c}{Cube} \\
LeWM & \multicolumn{3}{c}{249} & \multicolumn{3}{c}{252} & \multicolumn{3}{c}{219} & \multicolumn{3}{c}{279} \\
Fast-LeWM & \multicolumn{3}{c}{230} & \multicolumn{3}{c}{226} & \multicolumn{3}{c}{215} & \multicolumn{3}{c}{269} \\
\lwm{} & \multicolumn{3}{c}{207} & \multicolumn{3}{c}{239} & \multicolumn{3}{c}{210} & \multicolumn{3}{c}{227} \\
\bottomrule
}
\par
  \caption{\textbf{Runtime decomposition.}
All times are in ms. Action and Predict use CUDA events in a separate replay. Other includes search and timing differences. Total includes image encoding. Final rows report the number of timed solves.}\label{tab:timing}
  \end{table}

\section{Additional Theoretical Details}\label{app:theory-details}

\subsection{Proof of Proposition~\ref{prop:gap}}\label{app:proof-gap}
The sharing cost in Eq.~\eqref{eq:gain} equals the minimum over rank-$r$ orthogonal projectors $P$ of $\E_i[K_r(C_i)-\tr(PC_i)]$, vanishing if and only if a common projector is optimal almost surely.

\begin{proof}
Set $R_i=(\tau_i I-C_i)_+$. Then $C_i=\tau_i I+S_i-R_i$ and $K_r(C_i)=r\tau_i+\tr S_i$. For any rank-$r$ orthogonal projector $P$ with $P^\perp=I-P$,
\[
 K_r(C_i)-\tr(PC_i)=\tr(P^\perp S_i)+\tr(PR_i).
\]
Averaging over states and minimizing over $P$, the directional loss $\E_i\tr(P^\perp S_i)$ achieves minimum $\tail_r(\E_i S_i)$ while $\E_i\tr(PR_i)\in[0,r\,\E_i\tau_i]$ for every $P$, establishing both bounds.
\end{proof}

\subsection{Proof of Proposition~\ref{prop:reach}}\label{app:proof-reach}
\begin{proof}
Start at $\boldsymbol z_0=\boldsymbol e_1$ and set $x=\boldsymbol e_1^\top\boldsymbol z$, where $\boldsymbol e_1$ is the first standard basis vector in $\R^d$. Define $f_j(a)=\sqrt{2/d}\sin(2\pi j a)$ for $1\leq j\leq d$ and collect these components in $\boldsymbol f(a)$. At both steps, for $x>0$, apply
\[
 \boldsymbol z'=\boldsymbol z+\boldsymbol u(\boldsymbol z)\,a\,\boldsymbol e_1^\top\boldsymbol z,\qquad
 \boldsymbol u(\boldsymbol z)=\frac{(2-x)\boldsymbol e_1+\boldsymbol f(x-1)}{x}.
\]
The residual operator $a\boldsymbol u(\boldsymbol z)\boldsymbol e_1^\top$ has rank at most one. Drawing $a\sim\mathrm{Uniform}[0,1]$ at step one gives $\boldsymbol z_1=(1+a)\boldsymbol e_1$, and applying fixed action $1$ at step two gives $\boldsymbol z_2=2\boldsymbol e_1+\boldsymbol f(a)$. Orthogonality and zero mean of the sine functions on $[0,1]$ yield $\operatorname{Cov}(\boldsymbol z_2)=I_d/d$.
\end{proof}

\noindent\begin{minipage}[c]{0.46\linewidth}\raggedright
\captionsetup{type=figure,justification=raggedright,singlelinecheck=false}
\caption{\textbf{Endpoint covariance in Proposition~\ref{prop:reach}.}
For $d=2$, dots mark equally spaced first actions. Projecting the endpoints onto one fixed axis gives rank-one covariance (a). With a moving direction, no line contains the endpoint curve (b), and its covariance has rank two.}\label{fig:endpoints}
\end{minipage}\hfill\begin{minipage}[c]{0.52\linewidth}\includegraphics[width=\linewidth]{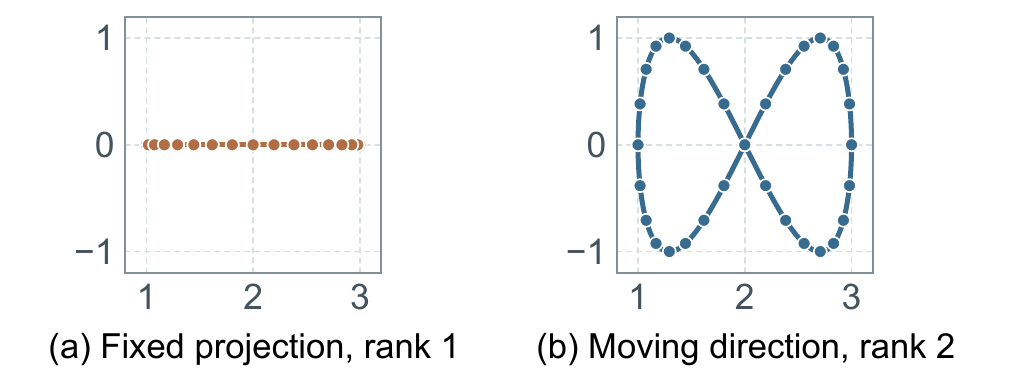}\end{minipage}\par

As Figure~\ref{fig:endpoints} illustrates, the endpoints in Proposition~\ref{prop:reach} trace a one-dimensional curve despite having full-rank covariance, separating local update rank from the affine span of multi-step outcomes.

\section{State Dimension, Subspace Geometry, and Action Ranking}
\label{app:additional_geometry}

\subsection{State Dimension and Update Rank}
\label{app:state_rank}

From each trained \lwm{} encoder and projection head, we estimate training principal components on the 192-dimensional embeddings, keep the leading $d$ directions, and apply a fixed orthogonal rotation plus scalar normalization. The $d=192$ condition uses the same rotation without truncation, and both prediction and goal evaluation operate solely on the retained coordinates. We sweep $d\in\{32,64,128,192\}$ and $r\in\{8,16,32,64\}$ ($r\leq d$) with $H=4$, $L=3$, and action hidden width 768 on disjoint splits of 4,096 training, 512 validation, and 1,024 test episodes. Fresh predictors minimize normalized five-step squared error via AdamW for 1,024 steps, selecting lowest-validation-error checkpoints independently of Table~\ref{tab:planning}.

In the standard sweep, state-conditioned branches have width 192. At $r=32$, widening the $d=32$ branch to 1,152 matches trainable parameters and multiply-accumulate operations per transition. We evaluate all feasible $(d,r)$ pairs on PushT and the compute-matched pair across all four tasks over three seeds on the 200 paired episodes, averaging outcomes across seeds before 5,000 bootstrap episode resamples, as listed in Table~\ref{tab:state_rank_matched}. Widening the compressed PushT predictor raises success from 73.7\% to 79.0\%, leaving an 8.2\,pp full-state gain across all seeds, while restricting Cube to starts outside the goal region raises the gain from 5.2 to 8.2\,pp. On PushT, marginal gains taper at higher capacities, adding 0.7\,pp with a 95\% interval from $-1.8$ to 3.2\,pp from $d=128$ to 192 at $r=32$ and 2.2\,pp with a 95\% interval from $-0.5$ to 5.0\,pp from $r=32$ to 64 at $d=192$.

\begin{table}[!htb]
\centering\small
\begin{tabular*}{\linewidth}{@{\extracolsep{\fill}}lrrrr@{}}
\toprule
CEM success (\%) $\uparrow$ & TwoRoom & PushT & Reacher & Cube \\
\midrule
$d=32,\ r=32$ (matched, width 1,152) & \textbf{96.5} & 79.0 & \textbf{87.0} & 80.7 \\
$d=192,\ r=32$ (width 192) & 95.8 & \textbf{87.2} & 85.2 & \textbf{85.8} \\
\midrule
Paired gain (pp) & $-0.7$ & $8.2$ & $-1.8$ & $5.2$ \\
95\% interval & $[-1.7,0.2]$ & $[4.2,12.2]$ & $[-5.5,2.0]$ & $[2.3,8.2]$ \\
\bottomrule
\end{tabular*}
\caption{\textbf{The benefit of retaining the full state depends on the task.}
Both predictors use rank-32 updates and matched computation (within 0.2\% MACs). Gains are computed before rounding.}
\label{tab:state_rank_matched}
\end{table}

\subsection{Controlled Subspace Rotation}
\label{app:rotation}

For state $\boldsymbol z_t=(x_t,y_t,w_t)^\top\in\R^3$ and action $\boldsymbol a_t=(u_t,v_t)^\top\in[-1,1]^2$, the transition $\boldsymbol z_{t+1}=\boldsymbol z_t+U_\alpha(\boldsymbol z_t)\boldsymbol a_t$ uses
\[
    U_\alpha(\boldsymbol z_t)=
    \begin{bmatrix}
        1 & 0 \\
        0 & \cos(\alpha/2) \\
        0 & s(x_t)\sin(\alpha/2)
    \end{bmatrix},
    \qquad
    s(x)=
    \begin{cases}
        1, & x\geq 0, \\
        -1, & x<0,
    \end{cases}
\]
with orthonormal columns so $\sq{\Delta\boldsymbol z_t}=u_t^2+v_t^2$ and principal angle $\alpha\in[0,\pi/2]$. For equal region weights and zero-mean isotropic actions of covariance $\sigma^2 I_2$, the pooled covariance is $\bar C=\sigma^2\operatorname{diag}(1,\cos^2(\alpha/2),\sin^2(\alpha/2))$. Since each local covariance has rank two, Eq.~\eqref{eq:gain} gives $G_2/\tr(\bar C)=\frac{1}{2}\sin^2(\alpha/2)$ with exact lower bound in Proposition~\ref{prop:gap}. With $P_0=U_\alpha(\boldsymbol z_0)U_\alpha(\boldsymbol z_0)^\top$, updates crossing the boundary satisfy $\sq{(I-P_0)\Delta\boldsymbol z_t}=v_t^2\sin^2\alpha\,\mathbf{1}\{s(x_t)\neq s(x_0)\}$, giving
\[
    \varepsilon_{\mathrm{path}}
    =
    \sin^2\alpha\,
    \frac{\E\sum_t v_t^2\mathbf{1}\{s(x_t)\neq s(x_0)\}}
         {\E\sum_t(u_t^2+v_t^2)}.
\]

Local transition maps are fitted by least squares on 256 actions per region augmented by permutations and sign flips, recovering exact dynamics for the adaptive predictor, while the start-fixed predictor retains the initial map and the global predictor projects onto the top two eigenvectors of $\bar C$ (breaking the $\alpha=90^\circ$ tie by continuity). Across $\alpha\in\{0^\circ,15^\circ,30^\circ,45^\circ,55^\circ,60^\circ,75^\circ,90^\circ\}$ and 2,048 starts, we evaluate top-1 agreement over 256 five-step uniform candidates against an independent goal sequence, drawing $x_0\sim\mathrm{Uniform}[-0.5,0.5]$ for crossing and retaining its sign with $|x_0|=6$ for the no-crossing control, plus continuous CEM on the first 200 crossing starts (300 candidates, 30 iterations, 30 elites, horizon five, actions clipped to $[-1,1]^2$, threshold 0.1). To predict top-1 agreement gaps across $|x_0|\in\{0.1,0.3,0.55,0.8,1.1,1.5,2.1,2.8,3.4,4.2\}$, we fit $\widehat{\Delta}(q)=\operatorname{clip}(\beta q,0,1)$ on 20 alternating angle-distance pairs and test on the 20 unseen combinations. Table~\ref{tab:rotation_results} summarizes both evaluations.

\begin{table}[!htb]
\centering\small
\begin{minipage}[t]{0.50\linewidth}
\centering
\setlength{\tabcolsep}{3pt}
\begin{tabular*}{\linewidth}{@{\extracolsep{\fill}}lrrr@{}}
\toprule
Predictor & Cross & No cross & CEM \\
\midrule
Global plane & 45.3 & 94.6 & 44.5 \\
Fixed at start & 41.6 & 100.0 & 40.0 \\
Adaptive & 100.0 & 100.0 & 94.5 \\
\bottomrule
\end{tabular*}
\end{minipage}\hfill
\begin{minipage}[t]{0.47\linewidth}
\centering
\setlength{\tabcolsep}{3pt}
\begin{tabular*}{\linewidth}{@{\extracolsep{\fill}}lrr@{}}
\toprule
Geometric predictor & MAE $\downarrow$ & RMSE $\downarrow$ \\
\midrule
Global sharing cost & 20.1 & 24.7 \\
Path missed energy & \textbf{5.6} & \textbf{8.7} \\
Sqrt global sharing cost & 19.4 & 22.2 \\
Sqrt path missed energy & \textbf{3.7} & \textbf{4.9} \\
\bottomrule
\end{tabular*}
\end{minipage}
\caption{\textbf{Controlled subspace rotation outcomes and gap prediction.}
The left panel reports top-1 agreement (\%) with and without boundary crossing plus continuous CEM success (\%) at $\alpha=55^\circ$. The right panel reports held-out gap prediction error (pp) under one-parameter calibration across 20 unseen angle and distance pairs.}
\label{tab:rotation_results}
\end{table}

\subsection{Action Ranking, Trajectory Geometry, and Error-Length Matching}
\label{app:ranking}\label{app:path_correlation}\label{app:error_matching}

Using the 96 reset states and 256 action sequences per task from Appendix~\ref{app:geometry}, we reserve the final 32 outcomes as goals and the remaining 224 as candidates, comparing adaptive and length-matched start-fixed predictors under the same frozen encoder. For encoded endpoint $\boldsymbol y_j$, predicted endpoint $\hat{\boldsymbol y}_j$, and goal $\boldsymbol g$, define $c_j=\sq{\boldsymbol y_j-\boldsymbol g}$ and $\hat c_j=\sq{\hat{\boldsymbol y}_j-\boldsymbol g}$. Pairwise accuracy measures sign agreement on candidate cost differences, $\operatorname{Overlap@}k=|\mathcal{A}_k\cap\widehat{\mathcal{A}}_k|/k$ uses fractional cutoff tie membership, and relative regret is $\mathcal{R}=\E[c_{\hat j}-c_\star]/\E[\bar c-c_\star]$ where $\hat j$ minimizes $\hat c_j$, $c_\star=\min_j c_j$, and $\bar c$ is mean candidate cost.

\begin{figure}[!htb]
    \centering
    \includegraphics[width=\linewidth]{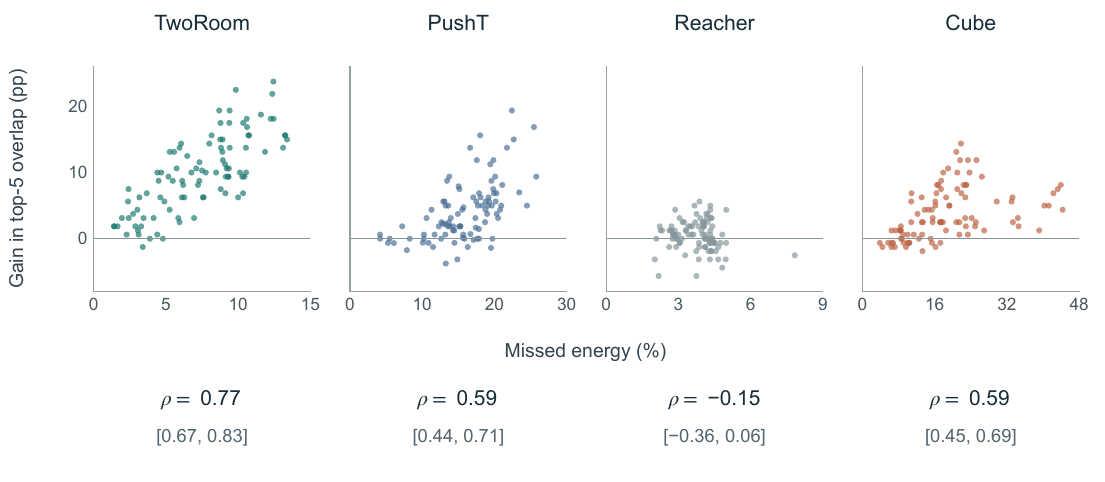}
    \caption{\textbf{The benefit of adaptation varies across initial states.}
    Each point represents one of 96 simulator reset states, comparing five-step motion outside the initial update subspace on independent sequences against the five-step top-5 overlap gain. Spearman correlations include 95\% bootstrap intervals over reset states, and horizontal scales differ across tasks.}
    \label{fig:geometry_choices}
\end{figure}

To correlate trajectory geometry with ranking gains across the 96 reset states, we estimate
\[
    \varepsilon_{\mathrm{path}}(i)
    =
    \frac{\sum_{j,t}\sq{(I-P_{i,0})\Delta\boldsymbol z_{i,j,t}}}
         {\sum_{j,t}\sq{\Delta\boldsymbol z_{i,j,t}}}
\]
on the first 112 simulator trajectories (full increments, $P_{i,0}$ projecting onto the initial update subspace) and measure five-step top-5 overlap gains against the 32 goals on the disjoint next 112 sequences, shown in Figure~\ref{fig:geometry_choices}.

To examine error magnitude versus direction, define prediction error $\boldsymbol e_j^m=\hat{\boldsymbol y}_j^m-\boldsymbol y_j$ for $m\in\{\mathrm{adaptive},\mathrm{fixed}\}$, giving goal-cost error $\hat c_j^m-c_j=2(\boldsymbol y_j-\boldsymbol g)^\top\boldsymbol e_j^m+\sq{\boldsymbol e_j^m}$. Shortening the larger error to $\ell_j=\min_m\norm{\boldsymbol e_j^m}$ while keeping directions yields $\tilde{\boldsymbol y}_j^m=\boldsymbol y_j+\ell_j\boldsymbol e_j^m/\norm{\boldsymbol e_j^m}$ (setting both to $\boldsymbol y_j$ if either is exact). Recomputing rankings with $\sq{\tilde{\boldsymbol y}_j^m-\boldsymbol g}$ reverses the 5.1\,pp top-5 advantage, whose 95\% bootstrap interval spans 4.7 to 5.6\,pp, to $-2.0$\,pp with a 95\% interval from $-2.2$ to $-1.8$\,pp across all tasks in Table~\ref{tab:ranking_horizons}, and shifts near-goal pairwise accuracy from $+2.9$ to $-0.9$\,pp. All 95\% intervals in this subsection use 5,000 paired bootstrap resamples of reset states within each task, weighting tasks equally.

\begin{table}[!htb]
\centering\small
\begin{tabular*}{\linewidth}{@{\extracolsep{\fill}}llrrrrr@{}}
\toprule
Metric (\%) & Update & TwoRoom & PushT & Reacher & Cube & Mean \\
\midrule
One-step pairs & Both & 94.5 & 92.4 & 92.4 & 78.7 & -- \\
\addlinespace[2pt]
Five-step pairs & Fixed & 83.6 & 82.9 & 93.1 & 70.7 & -- \\
 & Adaptive & \textbf{89.8} & \textbf{84.6} & \textbf{94.6} & \textbf{72.1} & -- \\
\addlinespace[2pt]
Five-step top-1 & Fixed & 37.6 & 21.3 & 31.4 & 16.5 & -- \\
 & Adaptive & \textbf{51.3} & \textbf{26.9} & \textbf{34.4} & \textbf{20.4} & -- \\
\addlinespace[2pt]
Physical success & Fixed & 91.3 & 59.1 & 42.1 & 54.6 & -- \\
 & Adaptive & \textbf{97.5} & \textbf{62.0} & \textbf{43.6} & \textbf{65.4} & -- \\
\midrule
Matched-error top-5 & Fixed & \textbf{75.0} & \textbf{49.5} & \textbf{66.5} & \textbf{37.3} & \textbf{57.1} \\
 & Adaptive & 72.5 & 48.3 & 63.6 & 35.8 & 55.1 \\
\addlinespace[2pt]
Original top-5 gain (pp) & & 10.2 & 4.6 & 1.2 & 4.4 & 5.1 \\
Matched top-5 gain (pp) & & $-2.5$ & $-1.2$ & $-2.9$ & $-1.5$ & $-2.0$ \\
\bottomrule
\end{tabular*}
\caption{\textbf{Extended action-ranking horizons and error-length matching.}
Top rows report pairwise accuracy, top-1 agreement against true latent cost, and five-step physical success on starts outside the goal region with at least one successful candidate. Bottom rows report five-step top-5 overlap after equalizing prediction error lengths for each candidate alongside gains before and after matching, with original top-5 overlap values reported in Table~\ref{tab:action_ranking}.}
\label{tab:ranking_horizons}
\end{table}

\end{document}